\documentclass[twoside]{article}

\newif\ifdraft

\usepackage{arxiv}
\renewcommand{\undertitle}{}  %
\usepackage{fancyhdr}

\usepackage[sort&compress]{natbib}%

\usepackage[lined,boxed,linesnumbered]{algorithm2e}

\usepackage{amsmath}

\usepackage{cite}

\usepackage[english]{babel}

\usepackage[right]{lineno}

\usepackage{multibib}

\usepackage{multicol}%

\usepackage{multirow}%

\usepackage{rotating}%

\usepackage{soul}%

\usepackage[table]{xcolor}

\usepackage[utf8]{inputenc} 

\usepackage{url} 

\usepackage{tikz}%

\usepackage{adjustbox}
\usepackage{siunitx}%
\usepackage[caption=false]{subfig}%

\usepackage[hidelinks]{hyperref}

\usepackage{orcidlink}

\definecolor{kelly}{HTML}{1c6b10}%

\usepackage[normalem]{ulem}%
\newcommand{\lorvolsout}{\bgroup\markoverwith{\textcolor{kelly}{\rule[0.5ex]{2pt}{0.6pt}}}\ULon}%

\newcommand{\modified}[1]{\ifdraft{\leavevmode\color{blue}{#1}}\else{\leavevmode\color{black}{#1}}\fi}

\newcolumntype{.}{D{.}{.}{-1}}\newcolumntype{M}[1]{>{\centering\arraybackslash}m{#1}}\newcolumntype{N}{@{}m{0pt}@{}}\newcolumntype{C}[1]{>{\centering\let\newline\\\arraybackslash\hspace{0pt}}m{#1}}\newcolumntype{Y}{>{\centering\arraybackslash}X}

\usepackage{booktabs}
\usepackage{tikz,pgfplots}
\usepgfplotslibrary{groupplots}
\pgfplotsset{compat=1.18}
\definecolor{color01}{HTML}{009ee3}
\definecolor{color02}{HTML}{e82e82}
\definecolor{skyblue}{RGB}{89, 189, 247} %
\definecolor{fuchsia}{RGB}{232, 46, 130} %
\definecolor{freshviolet}{RGB}{152, 48, 130}
\definecolor{softgray}{RGB}{112, 111, 111}
\usepackage{amssymb}

\newcommand{\sqsh}{SQS-H}
\newcommand{\sqshbs}{SQS-H$_\text{bs}$}

\newcommand{\pq}{SQS-S}
\newcommand{\sqss}{\pq}
\newcommand{\bcap}{BayCAP}
\newcommand{\bcappop}{BayCAP-ACC$^{(\mathrm{pop})}$}
\newcommand{\bcapsample}{BayCAP-ACC$^{(\mathrm{set})}$}
\newcommand{\bcaphf}{BayCAP-ACC$^{(\mathrm{hier})}$}
\newcommand{\bcapkdey}{BayCAP-KDEy}
\newcommand{\lsbin}{LS-Binning}

\newcommand{\haty}{\hat{Y}}
\newcommand{\classk}{\omega_k}
\newcommand{\classi}{\omega_i}
\newcommand{\classj}{\omega_j}

\newcommand{\killpunct}[1]{}

\title{Uncertainty-Aware Classifier Accuracy Prediction \\ under Prior Probability Shift}%

\author{
  Lorenzo Volpi\textsuperscript{1,2} \orcidlink{0009-0006-0851-8041} \And
  Alejandro Moreo\textsuperscript{2} \orcidlink{0000-0002-0377-1025} \And
  Fabrizio Sebastiani\textsuperscript{2} \orcidlink{0000-0003-4221-6427}
  \AND
  \normalfont\small
  \begin{tabular}{c}
    \textsuperscript{1}Dipartimento di Informatica, Università di Pisa, 56124 Pisa, Italy\\
    \textsuperscript{2}Istituto di Scienza e Tecnologie dell'Informazione,
      Consiglio Nazionale delle Ricerche, 56124 Pisa, Italy\\[2pt]
    \texttt{lorenzo.volpi@phd.unipi.it}, \texttt{\{lorenzo.volpi, alejandro.moreo, fabrizio.sebastiani\}@isti.cnr.it}
  \end{tabular}
}

\date{}

\begin{document}

\maketitle

\begin{abstract}
  \textit{Classifier accuracy prediction} (CAP) is the task of
  estimating the accuracy that a trained classifier will have on a set
  of datapoints characterized by \textit{dataset shift}, i.e., data
  sampled from a distribution different from the distribution from
  where the training data originated. We here propose two families of algorithms for CAP under \textit{prior probability shift}, an
  important type of dataset shift characteristic of anti-causal learning.  
  The first family uses surrogate quantifiers to guide data
  resampling, while the second adopts a Bayesian formulation.
  Importantly, these methods do not merely return a point
  estimate (i.e., the estimated accuracy of the classifier on the
  unlabelled data), but also return a measure of their uncertainty in
  this estimate. 
We examine the sources of uncertainty represented by each
proposed method and discuss the flexibility offered by
Bayesian modelling.
  Experiments on 15 publicly available datasets show that our
methods are competitive with strong CAP baselines, with one of our
Bayesian variants frequently achieving the best balance between
point-estimation accuracy and interval quality.
\end{abstract}


\section{Introduction}
\label{sec:introduction}

\noindent The accuracy that a classifier will obtain when applied to
new unlabelled data is usually estimated by cross-validation. However,
the assumption that this procedure returns \textit{reliable} estimates
rests on the assumption that the labelled test data used in the
cross-validation process are representative of the target unlabelled
data. In other words, cross-validation relies on the \textit{IID
assumption}, which states that the joint distribution $P(X,Y)$ from
which the labelled data are sampled and the joint distribution
$Q(X,Y)$ from which the unlabelled data are sampled, are the
same. When $P(X,Y)\neq Q(X,Y)$ we say we are instead in the presence
of \textit{dataset shift}~\citep{Quinonero:2009kl,
Moreno-Torres:2012ay}, and \textit{classifier accuracy prediction}
(CAP, also known as \textit{unsupervised accuracy
estimation}~\citep{deng2021are, Kivimaki:2025nr}, or
\textit{out-of-distribution error prediction}~\citep{XieW0C023}) can
no more be carried out by cross-validation, thus becoming an open
problem.\footnote{Throughout this paper, by CAP we will indicate a
task where no access to labels from distribution $Q(X,Y)$ is
assumed. Other works (e.g.,~\citep{Wang:2024kb}) assume instead that a
limited number of labels from $Q(X,Y)$ are available to help in the
prediction.}

Until a few years ago, little research had been conducted on CAP under
dataset shift, but in recent years the scientific community has
investigated the problem more vigorously, and has delivered algorithms
that address it~\citep{Garg:2022qv, Guillory:2021so, Kivimaki:2025nr,
Volpi:2025zm, Volpi:2025bx, Kivimaki:2026pd}.  Most solutions proposed
so far (and the present paper is no exception) address \textit{prior
probability shift} (PPS, a.k.a.\ \textit{label shift}), a type of
dataset shift that has sometimes been called \textit{the paradigmatic}
case of dataset shift~\citep{Ziegler:2024qq}.  

Most CAP works
published so far return, given a classifier $h$ and a set $U$ of
unlabelled datapoints, a \textit{point estimate} of the accuracy that
$h$ is going to have on $U$. However, since the returned estimate
is characterized by uncertainty, it would be desirable to
\textit{quantify} this uncertainty~\citep{Hofman:2026vn}; measuring
the uncertainty of the produced estimate is one of the goals of the
present paper.

The contributions of this paper are threefold. First, we propose a
family of resampling-based methods for uncertainty-aware CAP under
PPS. These methods rely on \textit{quantifiers} (i.e., models trained
to estimate the prevalence values of the classes in a set of
unlabelled datapoints; see~\citep{Esuli:2023os, Moreo:2026gd}) to
construct repeated labelled resamples resembling the target data, and
summarise the classifier's performance across these resamples to
obtain point and interval estimates.
Second, we develop a family of Bayesian CAP methods that specify
probabilistic models linking labelled validation data and unlabelled
target observations. These methods propagate posterior uncertainty
about unknown quantities to classifier performance, while allowing
prior knowledge to be incorporated explicitly.
Third, we systematically evaluate both approaches in terms of
point-estimation accuracy and interval quality, and investigate how
their uncertainty assessments depend on the available data and
modelling assumptions.

This paper is an extended version of our previous work
\citep{Volpi:2026bk}. The main methodological additions concern the
Bayesian approach, which in the earlier version targeted population
performance alone and was outperformed by resampling-based
methods. Here, we extend the framework in several ways, so as to infer
realised performance on finite target samples, introduce hierarchical
priors on class-conditional prediction rates, and develop an
alternative formulation based on class-conditional densities of
classifier scores. The resulting model clearly beats all
resampling-based approaches now, not only in terms of accuracy
prediction but also (and perhaps more importantly) in terms of
uncertainty quantification. Aside from this, we now present an
extended battery of experiments, and analyse how the methods behave
under different sample sizes, prior specifications, temperature
calibration, and amounts of distribution shift which, altogether
contribute to better understanding the relative merits of each
approach.

Our paper is organized as
follows. Section~\ref{sec:relatedwork} summarizes related work in CAP
under dataset shift, and in uncertainty quantification for CAP. 
In Section~\ref{sec:preliminaries} we set the notation we use, and review
our underlying distributional assumptions and the reasons why
cross-validated estimation of accuracy is unreliable under prior
probability shift. In Section~\ref{sec:twomethodsforCAP}, we describe the resampling-based new CAP methods that rely on surrogate quantifiers, while in
Section~\ref{sec:bayes} we propose a family of fully Bayesian approaches to CAP.
Section~\ref{sec:experiments} describes the experiments we have
carried out, while
Section~\ref{sec:conclusion} wraps up, pointing at avenues for further
research.

\section{Related work}
\label{sec:relatedwork}
Research on
CAP under dataset shift has grown substantially in recent
years. Earlier proposals include methods based on confidence scores,
domain-shift diagnostics, nearest-neighbour structure, or distribution
matching~\citep{Bhaskaruni:2018ad, Chen:2021jt, deng2021are,
Deng:2023db, elsahar-galle-2019-annotate, Garg:2022qv,
Hendrycks:2017qv, jiang2022assessing, Lu:2023rp, RedyukSRMB19,
You:2022kl, XieW0C023}. We focus here on the methods that are closest
to our setting, i.e., CAP under PPS, and on CAP methods that either
estimate contingency tables or quantify uncertainty.

The \textit{Difference of Confidence} (DoC)
method~\citep{Guillory:2021so} estimates the accuracy of a classifier
from changes in the confidence scores it returns. DoC constructs
shifted validation sets, measures how the average confidence changes
with respect to the original validation set, and trains a regressor to
map these confidence differences to differences in accuracy.  At
prediction time, the same difference is computed between the
validation set and the target set, and the regressor estimates the
accuracy of the classifier based on this difference of confidences.

More recent work has moved from directly estimating the value of a
single accuracy measure, to estimating the values of the entries of
the contingency table produced by the classifier. This is useful
because several evaluation measures can then be computed from the same
estimated table entry values. QuAcc~\citep{Volpi:2025zm} treats the
entries of the contingency table as classes of an auxiliary problem,
and estimates their prevalence by means of a PPS-robust quantifier.
LEAP~\citep{Volpi:2025bx} instead solves a system of linear equations
that the contingency table entry values must satisfy under PPS, also
using a PPS-robust quantifier for estimating class prevalence values
required by the equations.

\textit{Average Confidence} (AC) estimates classifier accuracy on
unlabelled data by averaging the confidence scores assigned to the
datapoints, where confidence is the largest predicted class
probability. \citet{Kivimaki:2025nr} show that, under appropriate
calibration on the target distribution, AC is an unbiased and
consistent estimator of accuracy. They also characterise the number of
correct predictions using a Poisson-binomial distribution, from which
interval estimates of realised accuracy can be obtained. To the best
of our knowledge, this is the first work in the CAP literature to
quantify uncertainty around the estimated accuracy.

\textit{Confidence-Based Performance Estimation} (CBPE) also targets the contingency table, but
models its entries as random variables whose values derive from the
classifier's confidence scores \citep{Kivimaki:2026pd}. This gives CBPE a natural mechanism
for measuring the uncertainty of the prediction. However, its
guarantees rely on the assumption that the classifier is calibrated on
the target distribution, and is limited to the binary regime. CBPE is
therefore the closest existing work to the uncertainty-aware
perspective adopted in the present paper, since it models uncertainty
over quantities from which evaluation measures can be
derived. Nevertheless, its uncertainty model is frequentist rather
than Bayesian, and thus does not provide a natural mechanism for
incorporating prior knowledge about the target contingency table or
the desired evaluation measures. To the best of our knowledge, no
Bayesian treatment of uncertainty in CAP has been proposed before the
present paper.

Our reliance on quantification also connects this work to
research on uncertainty in class prevalence estimation.
Existing approaches include
bootstrap-based confidence
intervals~\citep{Hopkins:2010fk, Daughton:2019ca, Tasche:2019qq, moreo2025efficient},
intervals derived under explicit statistical modelling
assumptions~\citep{Keith:2018lq}, and asymptotic confidence intervals
for specific quantifiers, such as the Ratio
Estimator~\citep{Vaz:2019eu} and the Probabilistic Classify \& Count (PCC)~\citep{denham2021gain}.

A different line of work formulates quantification as Bayesian
inference, returning a posterior distribution over the target class
prevalence values of the unlabelled set rather than a single point
estimate~\citep{Fiksel:2022bh}. BayesianCC~\citep{Ziegler:2024qq}
provides a Bayesian formulation of the well-known Adjusted Classify \& Count (ACC)~\citep{Forman:2005fk}, jointly
inferring target prevalences and class-conditional prediction rates
through a multinomial model of labelled validation counts and
unlabelled target prediction counts.  Bayesian formulations have also been proposed for other quantification methods, including Precise Quantifier~\citep{igiraneza2025estimating} for HDy~\citep{Gonzalez-Castro:2010fk}, MAPLS~\citep{ye2024label} for the EM method of \citet{Saerens:2002uq}, and BayesKDEy~\citep{Moreo:2026gm} for KDEy~\citep{Moreo:2025lq}.

Our work also draws on the broader statistical literature on Bayesian
modelling, particularly hierarchical priors and tempered posteriors.
Hierarchical priors enable partial pooling by learning shared prior
parameters jointly with the quantities of interest, shrinking
individual estimates towards a common level informed by the
data~\citep{Efron:1975ds, Gelman:2013bd}. This motivates our
hierarchical modelling of class-conditional prediction rates.  A
complementary line of work studies tempered posteriors, which raise
the likelihood to a power to adjust its influence relative to the
prior. Such formulations have been investigated as a means of
addressing model
misspecification~\citep{Grunwald:2017ic, Bissiri:2016gf}, including
approaches that select the power from
data~\citep{Grunwald:2017ic, Holmes:2017av}.

\section{Preliminaries}
\label{sec:preliminaries}

\subsection{Background and notation}
\label{sec:background}
In this section, we introduce
basic concepts and notation on classifier accuracy prediction and
uncertainty quantification.

Let $\mathcal{X}=\mathbb{R}^d$ denote the input space (a space of
vectors of covariates), and let
$\mathcal{Y}=\{\omega_1,\ldots,\omega_K\}$ denote the output space (a
space of classes). 

We assume we are in the presence of dataset shift
i.e., that the training and test data are
drawn from different distributions.
We use $P$ and $Q$ to denote the source and target probability
laws, respectively, including their marginal, conditional, and
induced distributions, as disambiguated by their arguments.
More specifically, we assume to be in the presence of prior
probability shift (PPS), such that
$P(Y)\neq Q(Y)$ and $P(X|Y)=Q(X|Y)$.

In this paper we assume by default that our classifiers are
probabilistic, i.e., that they generate a vector of class-specific
posterior probability estimates (one for each class).
This is not too restrictive, since most
classifiers generate a vector of class-specific scores that can be
converted into posterior probabilities estimates via calibration. In
this paper, though, we do not make any hard assumption on how
well-calibrated these classifiers are.

Let $h:\mathcal{X}\rightarrow \Delta^{K-1}$ denote a probabilistic
classifier mapping input $x\in\mathcal{X}$ into a vector
$\hat{p}=h(x)=(\hat{p}_1,\ldots,\hat{p}_K)$ of posterior probability
estimates, where $\hat{p}_k=\hat{P}(Y=\omega_k|X=x)$, and where
$\Delta^{K-1}$ denotes the standard probability simplex
\begin{align*}
  \Delta^{K-1} \ = & \ \{p\in\mathbb{R}^K: p_k\geq 0, \sum_{k=1}^K p_k=1\}
\end{align*} 
\noindent and where one can obtain a crisp prediction by simply
applying the Maximum a Posteriori (MAP) rule
$\hat{y}=\arg\max_{\omega_k \in \mathcal{Y}} \hat{P}(\omega_k | x)$.

A key property, which will be instrumental in the following sections,
is that for any deterministic and measurable function $f$ on
$\mathcal{X}$, the stationarity $P(X | Y)=Q(X | Y)$ implies that
$P(f(X) | Y)=Q(f(X) | Y)$; see also \citep[Lemma 1]{Lipton:2018fj} and
\citep{Tasche:2024qd}. As a direct consequence, if we take $f$ to be a
classifier $h$, this property implies the stationarity of the (crisp
and soft) classifier predictions, i.e., it implies that
$P(\haty|Y)=Q(\haty|Y)$ and $P(Z|Y)=Q(Z|Y)$, with $Z=h(X)$. 

We write $C$ to denote the
matrix of class-conditional classification rates, with
$C_{ij}=P(\haty=\omega_i|Y=\omega_j)$. We denote by
$\pi^P=(\pi^P_1,\ldots,\pi^P_K)\in\Delta^{K-1}$ the class prevalence
values of the source distribution, with $\pi^P_k=P(Y=\classk)$;
analogously, we write $\pi^Q=(\pi^Q_1,\ldots,\pi^Q_K)\in\Delta^{K-1}$
for the target distribution, with $\pi^Q_k=Q(Y=\classk)$.

We assume that classifier $h$ (i.e., the classifier whose accuracy we
aim to estimate) has already been trained on a set $L$ of labelled
datapoints which may no longer be available. We assume access to a
validation set $V$ of labelled datapoints (which will allow us to
train our accuracy predictors), with $L$ and $V$ drawn from the same
distribution $P$. Given a measure of accuracy $A$, CAP consists of
predicting the accuracy of $h$ on an unlabelled test set $U$ drawn
from a distribution $Q$ related to $P$ via PPS.
We write \(A(h,U)\) to denote the empirical value of measure $A$ on
set $U$. We restrict our attention to evaluation measures $A$ that can
be computed from a contingency table $T$, and write $A(T)$ when the
measure is applied directly to such a table.

Note that our goal is to estimate the performance of an already
trained classifier $h$, and not to improve its performance on the
target distribution $Q$. In this paper, we are interested not only in
the accuracy of classifier accuracy point estimates, but also in
characterizing the uncertainty associated with such estimates.

\subsection{Why Can't We Trust Cross-Validation Estimates Under Prior
Probability Shift?}
\label{sec:trust}
\noindent Assume our classifier accuracy measure is (``vanilla'')
accuracy (in symbols: $\operatorname{Acc}$), i.e., the fraction of
classification decisions that are correct, and assume we have an
arbitrarily good, unbiased estimate $\widehat{\operatorname{Acc}}_L$ of
the classifier's accuracy obtained by means of cross-validation on
training data $L$. Assume our labelled and unlabelled data are drawn
from distributions $P$ and $Q$, respectively, that are related via
PPS: can we trust our $\widehat{\operatorname{Acc}}_L$ estimate?  This
amounts to asking whether our estimator is unbiased under PPS, i.e.,
whether
\begin{align}
    \label{eq:lawofttotalprob1}
    \operatorname{Bias}(\widehat{\operatorname{Acc}}_L)\ \equiv & \
    \mathbb{E}_P[\widehat{\operatorname{Acc}}_L]-Q(\hat{Y}=Y)=0
\end{align}
\noindent where $\mathbb{E}_P$ indicates expectation (taken over all
possible sets $L$ of labelled datapoints from $P$) and $\hat{Y}$ is a random
variable ranging on the predicted class labels.  
Since our training data is drawn from distribution
$P$ and our estimate is unbiased, asymptotically it holds that
$\mathbb{E}_P[\widehat{\operatorname{Acc}}]=P(\hat{Y}=Y)$. Note that
\begin{align*}
  \begin{split}
    P(\haty=Y) = & \ \sum_{\classk\in\mathcal{Y}}
    P(\haty=\classk,Y=\classk) =\sum_{\classk\in\mathcal{Y}} P(\haty=\classk|Y=\classk)P(Y=\classk) \\
    Q(\haty=Y) = & \ \sum_{\classk\in\mathcal{Y}}
    Q(\haty=\classk,Y=\classk) = \sum_{\classk\in\mathcal{Y}}
    Q(\haty=\classk| Y=\classk)Q(Y=\classk)
  \end{split}
\end{align*}
\noindent The stationarity of the class-conditional classifier
predictions under PPS (Section~\ref{sec:background}) implies that the
class-conditional error rates are stationary as well. Let $C$ denote
the matrix with entries $C_{ij}=P(\haty=\classi|Y=\classj)$, and let
$\pi^P$ and $\pi^Q$ be the training and test class prevalence values,
respectively.
We can now rewrite our above equations as $$P(\haty=Y) =
\operatorname{diag}(C)^\top \pi^P \qquad Q(\haty=Y) =
\operatorname{diag}(C)^\top \pi^Q$$ where
$\operatorname{diag}(M)\in\mathbb{R}^n$ denotes the vector of diagonal
entries of $M\in\mathbb{R}^{n\times n}$.
Letting $d=\operatorname{diag}(C)$, it follows that
\begin{align}
  \label{eq:bias}
  \operatorname{Bias}(\widehat{\operatorname{Acc}}) = & \ d^\top \pi^P-d^\top \pi^Q=d^\top(\pi^P-\pi^Q)
\end{align}
PPS means that $\pi^P\neq \pi^Q$,
which thus implies that
$\operatorname{Bias}(\widehat{\operatorname{Acc}})=0$ holds only if
$d=\mathbf{0}$, or if $d \perp (\pi^P - \pi^Q)$.

The first condition ($d=\mathbf{0}$) corresponds to a degenerate case
in which the classifier has zero probability of making a correct
prediction, and can thus be safely excluded.
The second condition ($d \perp (\pi^P - \pi^Q)$) deserves further
attention, though. Note that, as both $\pi^P$ and $\pi^Q$ lie on the
probability simplex $\Delta^{K-1}$, if this condition is verified, then the
vector $(\pi^P - \pi^Q)$ lies in the linear subspace parallel to the
simplex, namely $\{x\in[-1,1]^{K}:\sum_{i=1}^K x_i=0\}$. Since $d$
contains the true positive rates of all classes, all its components
are non-negative, and orthogonality between $d$ and $(\pi^P-\pi^Q)$ is
thus highly restrictive and unlikely to arise in realistic settings.

For example, one case in which
$\operatorname{Bias}(\widehat{\operatorname{Acc}})=0$ irrespective of
$\pi^P$ and $\pi^Q$ is when the true positive rates (or recalls) for all the
classes are equal, i.e., when $d=\beta\,\mathbf{1}$ for some
$\beta\in[0,1]$. Unless the classifier is a perfect one ($\beta=1$), such a
configuration becomes highly unlikely. However, since this condition
does not depend on the class prevalence values (and more importantly,
on the unknown $\pi^Q$), we can check its validity by inspecting our estimate of $C$ using only training data. If the condition is approximately
satisfied, we may safely use our cross-validated estimate of accuracy,
even under suspected PPS.

In sum, the accuracy estimates obtained by cross-validation are
generally unreliable under PPS.

\subsection{Uncertainty-Unaware CAP}
\label{sec:uncertainty-agnostic}

As we have just seen, the bias of the cross-validation accuracy
estimator is caused by the change in the prior distribution. However,
under PPS, we can estimate the target class prevalence values and
correct our accuracy estimate.  Let $u=Q(\hat{Y})$ denote the
distribution of predicted labels in the target domain, and let $C$ be
the class-conditional confusion matrix with $d=\operatorname{diag}(C)$
as before. Under PPS, $u=C\pi^Q$ and thus $\pi^Q=C^{-1}u$ if $C$ is
invertible. Note that $u$ only requires unlabelled information and
that
$$
d^{\top}C^{-1}u=d^{\top}\pi^Q=\operatorname{Acc}_Q
$$
This is precisely the prevalence estimation implemented by Adjusted
Classify and Count (ACC) \citep{Forman:2005fk}. Since ACC is
Fisher-consistent under PPS \citep{Tasche:2017ij}, the resulting
accuracy estimate is also Fisher-consistent, thus eliminating the bias
of the estimator at the population level.

However, this formulation assumes exact knowledge of the quantities
involved. In practice, both $C$ and $u$ must be estimated from finite
samples, and the resulting prevalence estimates are subject to
sampling variability and potentially substantial estimation
errors. Although the plug-in correction provides a point estimate of
target accuracy, it does not explicitly account for these sources of
uncertainty. Addressing this limitation is the main objective of the
methods introduced in the following sections.

\section{Classifier accuracy prediction via surrogate quantifiers}
\label{sec:twomethodsforCAP}

As we have seen, changes in class prevalence can alter classifier
performance under PPS; for vanilla accuracy, this dependence is made
explicit in Equation~\ref{eq:bias}.  This observation suggests
estimating target performance by evaluating $h$ on labelled samples $\sigma$
displaying class prevalences close to those of
the target data $U$.
If we could estimate the target prevalences, we could generate such samples $\sigma$ by resampling from $V$.

All methods presented in this section share the same rationale:
although the target class prevalences are not observed, we can use a
quantifier as an auxiliary model to estimate them and guide this
resampling. A quantifier $q$ maps a finite sample $\sigma$ of
unlabelled instances to a vector of class prevalence estimates
$q(\sigma)\in\Delta^{K-1}$. We write $\hat\pi^Q=q(U)$ for its estimate
on the target sample.

We adopt aggregative quantifiers~\citep[\S4.2 in][]{Esuli:2023os},
which estimate prevalences from the outputs of a (typically
probabilistic) classifier that acts as a representation function.  For
any fixed measurable representation $f$, PPS implies $P(f(X)\mid
Y)=Q(f(X)\mid Y)$, allowing class-conditional output distributions
learned from labelled source data to be transferred to the target
domain.  This allows quantifiers to model distributions over posterior
probabilities rather than modelling covariate distributions directly, which can be challenging in high-dimensional spaces.

An aggregative quantifier may use either the target classifier $h$ or
a separately trained auxiliary classifier as its representation
function. It may be argued that using $h$ itself introduces circularity,\footnote{Our earlier workshop paper~\citep{Volpi:2026bk} indeed suggested that using the target classifier for quantification could introduce this circularity. We revise that interpretation here: reusing its outputs does not itself introduce any such circularity, although their informativeness affects prevalence estimation.}
i.e., that the measurement tool depends on the quantity to be
measured.  However, this is not the case: the outputs of $h$ are
observed, and PPS guarantees $P(h(X)\mid Y)=Q(h(X)\mid Y)$,
irrespective of its accuracy; this is typically all that a quantifier
requires for operating.\footnote{Classification accuracy alone
therefore does not determine the usefulness of a representation for
quantification. For example, a binary classifier that systematically
predicts the wrong class has zero accuracy, yet its predictions
contain all the information needed to predict the class prevalences
exactly.}  However, this invariance does not by itself guarantee
identifiability of the target prevalences, which also requires
sufficiently informative class-conditional output distributions.

The representation may be provided by $h$ itself or by a separately
trained auxiliary classifier $h'$. In the methods of this section, we
choose the latter, so that the representation used for quantification
can be selected independently of the classifier being evaluated.  The
auxiliary classifier $h'$ is trained on the validation data $V$
allocated to the quantifier, using cross-validation within those data
to obtain out-of-sample outputs for fitting the aggregation component.

We call this approach \emph{Surrogate Quantifier-based Sampling}
(SQS). All three variants evaluate $h$ on labelled resamples of size
$|U|$ drawn from $V$, and use the resulting performance values to
compute a mean point estimate and an empirical percentile interval.
These intervals summarise variation under the respective resampling
procedures; their nominal percentile levels do not by themselves
establish frequentist coverage for $A(h,U)$.

\subsection{\sqsh: Surrogate quantifier-based sampling with hard
prevalence matching}
\label{sec:RQBS}

\noindent Our first proposed CAP method based on quantification is
called \sqsh\ (standing for SQS with \underline{H}ard prevalence
matching). In short, the method predicts the prevalence of the target
distribution prior to resampling the validation set.
This method consists of these steps:
\begin{enumerate}
\item \label{step:quantifierH} Train a quantifier $q$ robust to PPS
  using $V$ as the training data;
 
\item \label{step:estimateH} Compute the class prevalence value
  estimates $\hat\pi^Q=q(U)$ for the unlabelled set $U$;
 
\item \label{step:subsampling} Generate $m$ sets of datapoints
  $\{\sigma_i\}_{i=1}^m$ with class prevalence values
  $\pi^{(i)}$ (approximately) equal to the estimated class
  distribution $\hat{\pi}^Q$ by drawing, with replacement, labelled
  datapoints uniformly at random from the class-specific subsets
  of validation set $V$;\footnote{The fact that we draw with
  replacement implies that the $\sigma_i$'s are \textit{bags}, and not
  sets. However, this is inessential, since no known quantification
  method depends on the fact that the datapoints in $\sigma_i$ are all
  distinct, which means that quantifiers can indifferently be applied
  to sets or bags.}
 
\item \label{step:testing} Compute the accuracy of $h$ on each of the
  $m$ sets, as $\{A(h,\sigma_i)\}_{i=1}^m$;
 
\item Use these accuracy values to compute $100(1-\alpha)\%$ empirical
  percentile intervals, and return the empirical mean as the point
  estimate, where $\alpha$ is the significance level.

\end{enumerate}
\noindent The rationale of this algorithm is the
following. Step~\ref{step:subsampling} simulates a sampling from a new
distribution $P'$ over the selected validation sets, with $P'(Y)\neq
P(Y)$. Step~\ref{step:subsampling} preserve the class-conditional
distributions, since the selected sets are still made of instances
drawn from the same conditional distributions as the original
validation data, i.e., $P'(X|Y)=P(X|Y)$. Under PPS between validation
and target data, it holds that $P(X|Y)=Q(X|Y)$, and thus
$P'(X|Y)=Q(X|Y)$ holds as well. Assuming our estimate of the class
prevalence target distribution is reasonably accurate, after
resampling we have $P'(Y)\approx Q(Y)$.
If PPS is the only source of shift, it follows that $P'(X,Y)\approx
Q(X,Y)$, since $P'(X,Y)$ is factorized as $P'(X|Y)P'(Y)$ and since
both factors are similar to the counterparts in $Q$. Consequently, the
accuracy of $h$ estimated on sets from $P'$ is a good approximation of
its accuracy on the target distribution $Q$.

Although simple, this method has important limitations. Its interval reflects only variation among the labelled resamples, conditional on the validation data. Second, \sqsh\
heavily relies on the fact that the class prevalence estimate supplied
by the surrogate quantifier are accurate; in other words, it does not
take into account the potential bias of the quantification estimate,
nor the uncertainty of the estimate itself.  The following variants
modify how prevalence estimates are obtained or used to generate the
resampled sets.

\subsection{\sqshbs: Surrogate quantifier-based sampling with
bootstrapped predictions}
\label{sec:SQShbs}

In this variant, we tackle the first of the limitations of \sqsh\ by
incorporating the variability of the target prevalence estimate via
bootstrap \citep{efron1994introduction}, i.e., by repeatedly sampling
with replacement from the observed data. This variant keeps the
quantifier trained on $V$ fixed, so it does not account for the
variability that results from fitting the quantifier on finite
validation data.  We call this variant \sqshbs.

In particular, we adopt the strategy proposed by
\citet{moreo2025efficient} which is specialized for aggregative
quantifiers and allows the prevalence estimates be obtained
efficiently by disentangling the classification inference from the
aggregation phase.  More specifically, we adopt the so-called
population-based strategy,\footnote{Other variants exists, including
the model-based strategy, in which the training variability is also
taken into account, and a combined approach that tackles model- and
population-based resampling simultaneously. We avoid these variants
since they are computationally expensive due to the need for
retraining the quantifier \citep{moreo2025efficient}.  } which seeks
to answer the following question: ``how much would our prevalence
estimate vary if we repeatedly collected new target samples?''  In
this variant, a series of prevalence estimates
$\hat\pi^Q_{(1)},\ldots,\hat\pi^Q_{(m)}$ are generated by inquiring a
fixed quantifier $q$ on a series of $m$ bootstrap resamples
$U_{(1)},\ldots,U_{(m)}$ of $|U|$ datapoints drawn with replacement
from $U$. For each estimate $\hat\pi^Q_{(i)}$, we draw a validation
sample $\sigma_i$ from $V$, and the rest of the algorithm remains
invariant.

As a frequentist approach, this method presents a series of
characteristics. First, bootstrap approaches require no prior
knowledge and are thus easily applicable in any context. Of course,
this may turn into a disadvantage in certain cases where some
pre-experimental knowledge could instead be exploited. Second,
bootstrap approaches are generic and can be applied to any
quantifier. Although the variant we use is tuned for aggregative
quantifiers, the vast majority of the quantification approaches, and
the ones that have demonstrated superior performance in recent
literature, are of this type, and they could thus become readily
adopted.

The resulting percentile interval combines variation in the bootstrap
prevalence estimates with variation among the labelled validation
resamples. This construction does not explicitly correct systematic
quantification error, though. %

\subsection{\pq: Surrogate quantifier-based sampling with soft
prevalence matching}
\label{sec:pq}

\noindent A limitation of \sqsh\ is that, while we can observe the
true prevalence values $\pi^{(i)}$ of our (resampled) validation sets, we cannot
observe the true prevalence $\pi^Q$ of $U$, since we can observe only
an estimate $\hat\pi^Q$, which is affected by quantification error.
\sqshbs\ represents the variability of $\hat\pi^Q$, but does not
account for a systematic error of $q$ on $U$.

We here propose a variant aimed at mitigating this limitation, that we
call \emph{\sqss}, standing for \emph{Surrogate Quantifier-based
Sampling with Soft prevalence matching}.  The key idea behind \pq\ is
to make the selection step dependent on any potential systematic
quantification error.  The rationale is that, whenever the quantifier
$q$ returns similar \emph{estimated} class prevalence values
$\hat{\pi}^{(i)}$ and $\hat{\pi}^Q$ for sets $\sigma_i$ and $U$,
respectively, their true class prevalence values $\pi^{(i)}$ and
$\pi^Q$ are hopefully similar too, if the quantifier was affected by
some systematic distortion.

A fundamental difference between \pq\ and other SQS variants
is that the quantifier $q$ should not be trained on the same
validation instances from which samples are later drawn, since this would
inevitably lead to overconfident prevalence estimates. Following this
rationale, we reserve part of the validation data for quantifier
training. A second important difference is that the validation sets
employed to estimate accuracy cannot be selected directly, as in other
SQS variants,
since the selection criterion now relies on similarity between
\emph{predicted} prevalence values. To address this issue, we first
draw $n$ initial sets whose prevalence values approximately cover the
probability simplex uniformly, and then retain the fraction $\gamma$
whose predicted prevalence values are closest to $\hat{\pi}^Q$. Note
that this algorithm introduces two hyperparameters: the fraction
$\gamma\in[0,1]$ and the criterion of dissimilarity (divergence)
$\mathcal{D}$.

\pq\ consists of the following steps:
\begin{enumerate}

\item \label{step:splitS}Randomly partition the validation set $V$
  into $V_{1}$ and $V_{2}$ via stratification, with
  $|V_{1}|\approx|V_2|$;
 
\item \label{step:quantifier} Train a quantifier $q$ robust to PPS
  using $V_{1}$;

\item Estimate the class prevalence of the unlabelled set
  $\hat\pi^Q=q(U)$;

\item \label{step:randomsamples} Draw $n$ random sets $\sigma_{i}$ by
  drawing with replacement from $V_{2}$, with each set characterised
  by different class prevalence values uniformly covering the
  probability simplex;

\item \label{step:estimatebags}Estimate class prevalence values
  $\hat\pi^{(i)}=q(\sigma_i)$ for all sets $\sigma_{i}$;

\item \label{step:selection}Take the $m=\lceil \gamma \,n\rceil$ sets
  $\sigma_i$ whose predicted prevalence is closest to $\hat\pi^Q$ in
  terms of a divergence function $\mathcal{D}$. We here adopt the L1
  distance, i.e., given $r_{i}=||\hat\pi^Q-\hat\pi^{(i)}||_1$ and
  $r_{(m)}$ the $m$-th closest such distance, we keep $I_\gamma=\{i:
  r_i\leq r_{(m)}\}$;

\item Compute the accuracy of $h$ $\{A(h,\sigma_j)\}_{j\in I_\gamma}$
  in each of the selected sets;
 
\item Use these accuracy values to compute $100(1-\alpha)\%$ empirical
  percentile intervals, and return the empirical mean as the point
  estimate, where $\alpha$ is the significance level.

\end{enumerate}

\noindent With respect to other SQS variants, \sqss\ presents the obvious
advantage that it can compensate systematic distortions of the
quantifiers, but surely it does so not for free.
The split of $V$ trades the data available for fitting the quantifier
($V_1$) against those available for generating candidate samples
($V_2$). The resulting interval also depends on the distance
$\mathcal{D}$, the candidate prevalence distribution, and the
selection fraction $\gamma$. Its spread reflects both variation among
resampled instances and differences between the class mixtures
retained by approximate matching. It does not propagate uncertainty
from refitting the quantifier or from estimating the class-conditional
distributions on $V_2$.

\section{Bayesian classifier accuracy prediction}
\label{sec:bayes}

Bayesian inference provides a framework for estimating classifier
performance through an explicit probabilistic model of the observed
data and unknown quantities. A prior distribution encodes assumptions
or available knowledge about these quantities, while the likelihood
describes their relationship with the labelled validation data and the
unlabelled target observations. Their combination yields a posterior
distribution from which performance estimates and credible intervals
can be derived.  In our setting, the quantity of interest is the
performance $A(h,U)$ of a fixed classifier $h$ on an unlabelled target
set $U$.

Rather than specifying a probabilistic model directly for a particular
evaluation measure, we model the posterior distribution of the target
contingency table. This choice makes the method metric-agnostic: once
posterior samples of the contingency table are available, posterior
samples of any contingency-table-based evaluation measure can be
obtained by applying the corresponding functional to each sampled
table.

As from Section~\ref{sec:background}, we use $C$ to denote the
classifier prediction rates with (estimated) entries
$C_{ij}=P(\hat{Y}=\omega_i\mid Y=\omega_j)$, where
$\hat Y=\arg\max_{\classi}h_i(X)$ denotes the crisp prediction of the
fixed classifier $h$; this matrix is assumed to be shared by
distributions $P$ and $Q$ under PPS.

In what follows, we present a series of methods of increasing
sophistication with respect to the sources of uncertainty taken into
account, and we use \bcap\ as a common prefix for such variants.

\subsection{Bayesian CAP through class-conditional crisp predictions}

As a first approach, we
adopt the BayesianCC model of~\citet{Ziegler:2024qq}, originally
proposed as a quantification method, which performs Bayesian inference
over the source prevalences, target prevalences, and the conditional
prediction matrix. In particular, the posterior is given by
\[
  p(\pi^P,\pi^Q,C\mid V,U) \propto p(V,U\mid \pi^P,\pi^Q,C)\,
  p(\pi^P,\pi^Q,C)
\]
Following~\citet{Ziegler:2024qq}, Dirichlet priors can be placed on
the simplex-valued parameters $\pi^P$, $\pi^Q$, and on the columns of
$C$.
The model assumes the sampling process
\begin{align*}
  \begin{split}
    (n^s_{Y=\omega_1},\ldots,n^s_{Y=\omega_K}) \mid \pi^P &\sim \mathrm{Multinomial}(n^s,\pi^P) \\
    (f_{1j},\ldots,f_{Kj}) \mid n^s_{Y=\omega_j},C &\sim \mathrm{Multinomial}(n^s_{Y=\omega_j}, C_{:j}) \quad j=1,\ldots,K \\
    (n^t_{\hat{Y}=\omega_1},\ldots,n^t_{\hat{Y}=\omega_K}) \mid
    \pi^Q,C &\sim \mathrm{Multinomial}(n^t,C\pi^Q)
  \end{split}
\end{align*}
\noindent where $n^s=|V|$ and $n^t=|U|$. Here, $n^s_{Y=\omega_j}$
denotes the number of validation instances whose true class is
$\omega_j$; $f_{ij}$ denotes the number of validation instances with
predicted class $\omega_i$ and true class $\omega_j$; and
$n^t_{\hat{Y}=\omega_i}$ denotes the number of target instances
predicted as class $\omega_i$.

After drawing $m$ posterior sets \( \{(\pi^Q_{(r)},C_{(r)})\}_{r=1}^m
\sim p(\pi^Q,C\mid V,U), \) we construct, for each draw, the
corresponding normalized target contingency table \( T_{(r)} =
C_{(r)}\operatorname{Diag}(\pi^Q_{(r)}) \), where entry $(i,j)$ in
$T_{(r)}$ represents one posterior draw of the joint probability
$Q(\hat{Y}=\classi,Y=\classj)$, and $\operatorname{Diag}(v)$ is a
function returning the matrix with diagonal $v$.  Given any evaluation
measure $A$ expressible as a function of a contingency table, we
obtain posterior samples of the corresponding target performance as
$\{A(T_{(r)})\}_{r=1}^m$. Thus, the posterior distribution over the
evaluation measure is the \emph{pushforward} of the posterior
distribution over target contingency tables through the metric
functional $A$.
We use the resulting empirical posterior distribution to compute
\(100(1-\alpha)\%\) posterior credible intervals and report its mean
as a point estimate.  We call \bcappop\ this variant, since the
underlying model BayesianCC is actually a Bayesian model of the ACC
quantifier.

While this model successfully keeps track of the confusion matrix
uncertainty and the quantification estimate uncertainty, it does so
only at the population level. That is, the draws $\pi^Q_{(r)}$ and
$C_{(r)}$ (and therefore the draws resulting from the pushforward
$T_{(r)} = C_{(r)}\operatorname{Diag}(\pi^Q_{(r)})$ and, ultimately,
$A(T_{(r)})$), are representative of their respective population
parameters. By contrast, we are interested in measuring the
uncertainty of the accuracy in the specific finite sample $U$.  In
the next section, we extend the model to account for the uncertainty
of the realised contingency table.

\subsection{Adding finite-sample level uncertainty}
\label{sec:realised}

In this section, we present \bcapsample, a method that also takes into
account the finite sampling variability.

Assume that the population parameters $\pi^Q$ and $C$ are known, as
well as $n^t_{\hat Y=\omega_i}$, the number of examples predicted to
belong to each class $\omega_i$ (these parameters are indeed computed
by BayesianCC).  Since the target conditional distribution of the
unknown true-class can be computed using Bayes' theorem as
\begin{align*}
  \rho_{ij} = Q(Y=\classj\mid\hat{Y}=\classi) =
  \frac{C_{ij}\pi^Q_j}{\sum_{l=1}^K C_{il}\pi^Q_l}
\end{align*}
\noindent we can model the finite-sample variability as a confusion
matrix of realized (crisp) counts $\tilde n_{ij}^U\in\mathbb{N}$ (the
number of instances belonging to class $\omega_j$ predicted to be in
class $\omega_i$) as independent multinomial draws
\begin{equation*} (\tilde n_{i1}^U,\ldots,\tilde n_{iK}^U) \sim
  \mathrm{Multinomial}(n^t_{\hat{Y}=\classi},\rho_{i\cdot}) \qquad
  i=1,\ldots,K
\end{equation*}
The accuracy $A(\tilde T)$ of table $\tilde T$ with entries $\tilde
n_{ij}^U / n^t$ is a (pushforward) draw from the predicted
distribution of the realised sample $U$. The rest of the method is
unchanged. In addition to uncertainty about the population parameters,
\bcapsample\ represents uncertainty about the unknown labels of the
observed target sample.

\subsection{A hierarchical prior on class-conditional prediction
rates}
\label{sec:hierprior}

The prior on the class-conditional prediction matrix $C$ also induces
a prior on classifier performance. In particular, assigning
independent uniform Dirichlet priors to its columns,
$C_{:j}\sim\mathrm{Dir}(\mathbf{1}_K)$, implies
\(C_{jj}\sim\mathrm{Beta}(1,K-1)\).  Thus, each recall has prior mean
$1/K$, while the concentration of each column is $K$. When validation
data are scarce relative to the number of classes, this prior can
substantially shrink recalls towards $1/K$.

The effect follows from Dirichlet--multinomial conjugacy. Given
validation counts alone, the posterior mean of the recall is
\[
  \mathbb{E}[C_{jj}\mid V] = \frac{f_{jj}+1}{n^s_{Y=\classj}+K} =
  \frac{n^s_{Y=\classj}}{n^s_{Y=\classj}+K}
  \frac{f_{jj}}{n^s_{Y=\classj}} +
  \frac{K}{n^s_{Y=\classj}+K}\frac{1}{K}
\]
For recalls above $1/K$, this shrinkage lowers the estimated
class-conditional accuracy and may consequently displace the
performance interval.\footnote{This expression illustrates the effect
of the prior using validation data only; the full posterior also
conditions on the target predictions.}

We replace this fixed shrinkage with a hierarchical prior that learns
a common recall level and the degree of variation across classes,
separately. Let
\[
  r_j=C_{jj} \qquad C_{ij}=(1-r_j)\phi_{ij}\qquad i\neq j
\]
where $r_j$ is the recall of class $\classj$ and
$\phi_{:j}=(\phi_{ij})_{i\neq j}\in\Delta^{K-2}$ describes how its
errors are distributed among the other classes. We specify
\begin{align*}
  \mu &\sim U(0,1), \\
  u_\nu,\ u_\kappa &\stackrel{\mathrm{iid}}{\sim} U(0,1)
                     \qquad
                     \nu=\frac{1-u_\nu}{u_\nu}
                     \qquad
                     \kappa=\frac{1-u_\kappa}{u_\kappa}, \\
  r_j\mid\mu,\nu
      &\sim\mathrm{Beta}\big(\nu\mu,\nu(1-\mu)\big) \\
  \phi_{:j}\mid\kappa
      &\sim\mathrm{Dir}\big(\kappa\cdot\mathbf{1}_{(K-1)}\big)
        \qquad j=1,\ldots,K
\end{align*}
Here, $\mu$, $u_\nu$, and $u_\kappa$ are mutually
independent;\footnote{We parameterize the Beta distribution by its
mean $\mu$ and concentration $\nu$: setting $a=\nu\mu$ and
$b=\nu(1-\mu)$ in $\mathrm{Beta}(a,b)$ gives mean $\mu$ and variance
$\mu(1-\mu)/(1+\nu)$.}  conditional on the hyperparameters, recalls
and error-share vectors are independent within and across classes.

The parameter $\mu$ represents the common recall level, while $\nu$
controls pooling: larger values favour similar recalls, while smaller values allow greater differences between classes. The
parameter $\kappa$ controls the distribution of errors: values below
one favour concentration on a few alternative classes, whereas values
above one favour more evenly distributed errors. (For $K=2$, each
error-share vector contains only the value one, and $\kappa$ is
omitted.)

We place hyperpriors (i.e., the priors on parameters controlling other
priors) on the shared parameters $\mu$, $\nu$, and $\kappa$, allowing
the data to inform both the common recall level and the concentration
parameters. These parameters are inferred jointly with $C$ and
$\pi^Q$, propagating uncertainty about the degree of pooling to the
performance estimates.

We retain the prior $\pi^Q\sim\mathrm{Dir}(\mathbf{1}_K)$,
independently of the hierarchy, and the original likelihood
\begin{align*}
  f_{:j}\mid C
  &\sim\mathrm{Multinomial}
    \big(n^s_{Y=\classj},C_{:j}\big)
    \qquad j=1,\ldots,K \\
  n^t_{\hat Y}\mid\pi^Q,C
  &\sim\mathrm{Multinomial}(n^t,C\pi^Q)
\end{align*}
where validation class counts are treated as given and $n^t_{\hat Y}$
is the vector of observed target prediction counts.

We call the resulting method \bcaphf, from ``hierarchical''. All parameters, including $\mu$,
$\nu$, and $\kappa$, are inferred jointly, so uncertainty about the
amount of pooling is propagated to the performance estimates. We then
apply the realised-table sampling procedure of
Section~\ref{sec:realised} to obtain posterior draws of $A(h,U)$. The
hierarchical prior replaces shrinkage towards the fixed value $1/K$
with partial pooling learned from the data; its usefulness depends on
whether the assumed shared structure adequately describes the
classifier's class-conditional rates.

\subsection{Bayesian CAP through class-conditional score densities}
\label{sec:bcapkdey}

\noindent So far, we have considered a Bayesian model of ACC~\citep{Forman:2005fk}, but stronger quantification approaches exist in the literature.
We here propose \bcapkdey, a method that combines Bayesian
quantification with posterior sampling of the unknown target labels using a Bayesian model of KDEy~\citep{Moreo:2025lq}.
Unlike the preceding methods, it uses the full probability vectors
returned by $h$, rather than its crisp predictions alone, in order to infer the
target class prevalences and the classifier's performance on $U$.

Let $Z=h(X)$ and let $f_j$ denote the class-conditional density of $Z$
given $Y=\classj$. Since $h$ is fixed, PPS implies that these
densities are shared by the source and target distributions. We
estimate them from the labelled validation set using kernel density
estimation, i.e.,
\[
  \hat f_j(z) = \frac{1}{|V_j|} \sum_{x\in
  V_j}\mathcal{K}_b\bigl(z,h(x)\bigr) \qquad V_j=\{x\in
  V:Y(x)=\classj\}
\]
where $\mathcal{K}_b$ is a kernel with bandwidth $b$.  The validation
outputs are obtained directly from $h$, which was trained on the
separate labelled set $L$.

For the target set $U=\{x_i\}_{i=1}^{n}$, let $z_i=h(x_i)$.  Under
the class-conditional mixture model, the likelihood is
\[
  p(z_{1:n}\mid\pi^Q,V) = \prod_{i=1}^{n} \sum_{j=1}^{K}\pi_j^Q\hat
  f_j(z_i)
\]
Following BayesKDEy~\citep{Moreo:2026gm}, we combine this likelihood
with a prior 
\[
  p(\pi^Q\mid z_{1:n},V) \propto p(\pi^Q) \prod_{i=1}^{n}
  \sum_{j=1}^{K}\pi_j^Q\hat f_j(z_i)
\]
on the target prevalences. We use $\pi^Q\sim\mathrm{Dir}(\mathbf{1}_K)$ by default, although
informative priors can be used when relevant knowledge is available.
This construction does not require the outputs of $h$ to be
calibrated: they serve as representations whose class-conditional
densities are estimated from labelled data.

Our objective is the accuracy of $h$ on the observed set $U$.  For
each posterior draw $\pi^Q_{(r)}$, Bayes' rule gives the conditional
class probabilities
\[
  w_{ij}^{(r)} = \Pr\bigl(Y_i=\classj\mid z_i,\pi^Q_{(r)},V\bigr) =
  \frac{\pi_{(r),j}^Q\hat f_j(z_i)}
  {\sum_{\ell=1}^{K}\pi_{(r),\ell}^Q\hat f_\ell(z_i)}
\]
We then sample
\[
  Y_i^{(r)} \mid z_i,\pi^Q_{(r)},V \sim
  \mathrm{Categorical}\bigl(w_{i1}^{(r)},\ldots,w_{iK}^{(r)}\bigr)
  \qquad i=1,\ldots,n
\]
The labels are sampled independently conditional on the same
prevalence draw $\pi^Q_{(r)}$; marginally, they share the uncertainty
about $\pi^Q$.

Keeping the observed crisp predictions $\hat
y_i=\arg\max_{\classj}z_{ij}$ fixed, we construct the normalised
realised contingency table
\[
  \tilde T_{(r),kj} = \frac{1}{n}\sum_{i=1}^{n} \mathbf{1}\{\hat
  y_i=\classk,\;Y_i^{(r)}=\classj\}
\]
Applying the evaluation measure to each table yields posterior draws
$\{A(\tilde T_{(r)})\}_{r=1}^{m}$ of classifier performance on $U$. We
report their mean as the point estimate and their $\alpha/2$ and
$1-\alpha/2$ quantiles as a $100(1-\alpha)\%$ credible interval. No
separate estimate of the class-conditional prediction matrix $C$ is
required.

The resulting posterior accounts for uncertainty about the target
prevalences and about the unknown labels of the observed target
instances. However, it is conditional on the estimated densities $\hat f_j$,
which are held fixed: uncertainty in their estimation from $V$ is not
propagated, and misspecification of these densities may affect both
point estimates and interval coverage.

\section{Sources of uncertainty represented by the methods}
\label{sec:uncertainty}

The methods we have presented in
Sections~\ref{sec:twomethodsforCAP}~and~\ref{sec:bayes} differ in the
elements they treat as fixed or variable in the model, which
ultimately affect the interval estimates. This section serves as a
recap of these methods centered on their differentiating aspects in
terms of the treatment of uncertainty.

We compare the methods along three dimensions: (i) whether they
propagate uncertainty in quantities learned from finite validation
data, (ii) how they represent uncertainty about target prevalences,
and (iii) how they represent performance on finite target samples.

\begin{table}[tb]
  \scriptsize \centering
  \caption{Treatment of uncertainty in the proposed methods.
  }
  \label{tab:uncertainty}
  \setlength{\tabcolsep}{4pt} \renewcommand{\arraystretch}{1.15}
  \begin{tabular}{@{} p{0.14\linewidth} p{0.23\linewidth}
    p{0.27\linewidth} p{\dimexpr0.36\linewidth-24pt\relax} @{}}
    \toprule    
    & Validation estimation
    & Target prevalence 
    & Finite-sample  \\
    Method
    & uncertainty
    & uncertainty
    & performance \\
    \midrule

    \sqsh
    & Not propagated
    & Fixed estimate
    & Labelled resampling \\

    \sqshbs
    & Not propagated
    & Target bootstrap
    & Labelled resampling \\

    \pq
    & Not propagated
    & Approximate matching
    & Selected labelled resamples \\

    \bcappop
    & Posterior over $C$
    & Joint posterior with $C$
    & Population performance only \\

    \bcapsample
    & Posterior over $C$
    & Joint posterior with $C$
    & Target labels conditional on crisp predictions \\

    \bcaphf
    & Posterior over $C$ and hierarchical prior \mbox{parameters}
    & Joint posterior with $C$ and hierarchical prior \mbox{parameters}
    & Target labels conditional on crisp predictions \\

    \bcapkdey
    & KDE estimation \mbox{uncertainty} not \mbox{propagated}
    & Posterior conditional on fitted densities
    & Target labels conditional on scores \\

    \bottomrule
  \end{tabular}
\end{table}

Table~\ref{tab:uncertainty} summarises how the proposed methods
generate their performance distributions. The resampling-based methods
hold the fitted quantifier and the empirical class-conditional
distributions fixed. Their intervals reflect variation under the
specified resampling and selection procedures.  The Bayesian methods
instead propagate posterior uncertainty under an explicit model,
although the quantities included in that model differ across variants.

\section{Experimental setup}
\label{sec:experiments}

\noindent In this section, we describe how we evaluate the proposed
uncertainty-aware CAP methods under PPS, jointly analysing
point-es\-ti\-ma\-tion accuracy and interval quality.

\subsection{Datasets}
\label{sec:datasets}

\noindent We evaluate the proposed CAP methods on tabular
classification datasets from the UCI Machine Learning
Repository.\footnote{\url{https://archive.ics.uci.edu}}
We restrict our attention to the 5 largest binary and 10 largest multiclass datasets accessible through
QuaPy\footnote{\url{https://hlt-isti.github.io/QuaPy/index.html}}~\citep{Moreo:2021bs}.
The selected datasets display a variety of characteristics: the number
of instances ranges from 830 (\textsf{mammographic}) to 1,024,749
(\textsf{poker\_hand}); the number of features ranges from 5
(\textsf{mammographic}) to 617 (\textsf{isolet}); the number of
classes ranges from 2 (all binary datasets) to 26 (\textsf{isolet} and
\textsf{letter}).  Since some of our methods require class-conditional
resampling, in multiclass datasets we discard classes with fewer than
100 instances overall, and fewer than 10 instances in the validation
set $V$. This filter only drops one of the 8 classes of
\textsf{poker\_hand}.

\subsection{Classifier-training algorithms}
\label{sec:classifiers}

\noindent In order to generate the classifiers whose accuracy we aim
to predict, we consider five standard learning algorithms: Logistic
Regression (LR), $k$-Nearest Neighbours (kNN), Support Vector Machines
(SVM), MultiLayer Perceptrons (MLP), and Random Forests (RF).
All classifiers are trained using the implementations provided by
scikit-learn~\citep{Pedregosa:2011yo}. We leave all hyperparameters at
their default values.  The implementation we use for SVM corresponds
to scikit-learn's
\textsf{SVC},\footnote{\url{https://scikit-learn.org/stable/modules/generated/sklearn.svm.SVC.html}}
which by default uses the RBF kernel.

\subsection{Baselines}
\label{sec:baselines}
\noindent As baselines against which we test the performance of our
methods, we use DoC~\citep{Guillory:2021so},
QuAcc~\citep{Volpi:2025zm}, LEAP~\citep{Volpi:2025bx},
AC~\citep{Kivimaki:2025nr}, and CBPE~\citep{Kivimaki:2026pd}.

For DoC, we use our own implementation, since no public implementation
was released by the authors. For QuAcc, we use the
QuAcc-\(K{\times}K\) variant, which estimates the entries of the
contingency table by reducing the problem to $K$ quantification tasks
over the $K$ classes. For LEAP, we use O-LEAP, the overconstrained
variant that takes into account all the equations governing the
contingency-table entries. For QuAcc and LEAP, we use the original
implementations available
online.\footnote{\url{https://github.com/lorenzovolpi/cap-ml}.}
Since AC~\citep{Kivimaki:2025nr} and
CBPE~\mbox{\citep{Kivimaki:2026pd}} assume posterior probabilities to
be calibrated for the target distribution, we first recalibrate them
using calibration methods specifically designed for PPS. In
particular, we experimented with the calibrators
LasCal~\citep{popordanoska2024lascal} and \lsbin~\citep{lsbin.2021},
and report results only for \lsbin, which performed better in our
experiments.\footnote{For LasCal, we used the authors' implementation:
\url{https://github.com/tpopordanoska/label-shift-calibration}.  For
\lsbin, we used our own implementation, as no official implementation
was publicly available.}
We use the publicly available source code for AC\footnote{\url{https://github.com/JuhaniK/AC_trials}} and CBPE\footnote{\url{https://github.com/JuhaniK/CBPE-experiments}} released by their authors; since the available CBPE implementation only supports binary
problems, we evaluate this baseline only on binary datasets.

We exclude several previously proposed CAP methods from our
comparison; some \citep{Chen:2021jt, jiang2022assessing} rely on
assumptions that are too restrictive for our setting, while others
\citep{Garg:2022qv, XieW0C023, Deng:2023db, Lu:2023rp} were not
competitive in preliminary experiments.

The code that reproduces all our experiments is available on
GitHub.\footnote{\url{https://github.com/lorenzovolpi/Uncertainty-Aware-CAP}.}

\subsection{Evaluation measures}
\label{sec:evaluationmeasures}

\noindent We evaluate the competing CAP methods along two dimensions:
point-estimation accuracy and quality of the interval estimates.

For evaluating point estimates, we use absolute error (AE). Given a
fixed classifier $h$, for a generic classifier accuracy measure $A$,
AE is defined as $ |A(h,U_i) - \widehat{A}(h,U_i)| $, where $A(h,U_i)$
is the true accuracy of classifier $h$ on the $i$-th test set $U_i$,
and $\widehat{A}(h,U_i)$ is the corresponding value predicted by the
CAP method. In our experiments, the target classifier accuracy measure
$A$ is vanilla accuracy (Acc), which is one of the most widely used
measures of classifier effectiveness.
In Appendix~\ref{app:other-measures} we report results we have obtained using macro-$F_1$ in place of vanilla accuracy; the main conclusions largely hold for this measure as well.

For uncertainty evaluation, we rely on coverage and amplitude of the
interval estimates generated by each method. Let $[\ell_i,u_i]$ be the
interval estimate generated by a given method at $\alpha=0.05$
significance level for the $i$-th test sample, and let $a_i=A(h,U_i)$
be the corresponding true accuracy. Coverage ($\mathcal{C}$) is
defined as the fraction of the $N$ test samples for which the true
accuracy falls within the predicted interval, i.e., $ \mathcal{C} =
\frac{1}{N}\sum_{i=1}^{N} \mathbf{1}[\ell_i \leq a_i \leq u_i] $.
Amplitude ($\mathcal{A}$) is defined as the average width of the
predicted intervals, i.e., $ \mathcal{A} = \frac{1}{N}\sum_{i=1}^{N}
(u_i-\ell_i) $. A good interval estimate should thus exhibit high
coverage and low amplitude. Since these two objectives are
conflicting, we also report the mean Winkler score ($\mathcal{W}$),
which combines them into a single measure. For a given interval
$[\ell_i,u_i]$ and true accuracy $a_i$, the Winkler
score~\citep{Gneiting:2007im} at significance $\alpha$ is defined as
\begin{align*}
  \mathcal{W}_i =
  (u_i-\ell_i) + 
  \frac{2}{\alpha}\left(\max\{0, \ell_i - a_i\} + \max\{0, a_i - u_i\}\right)
\end{align*}
\noindent Lower values of AE, amplitude, and Winkler score indicate
better performance, while higher values of coverage are preferable.
Throughout all experiments, we use nominal level $(1-\alpha)=0.95$.

\subsection{Evaluation protocol}
\label{sec:evaluationprotocols}

\noindent The experimental protocol we adopt is as follows. Given a
labelled collection $D$ of pairs $(x_i,y_i)$, we split it into a
training set (70\%) and a test set $U$ (30\%) via stratified
sampling. We further split, with stratification, the training set into
a set $L$ (50\%), used for training the classifier $h$, and a
validation set $V$ (50\%), used for training %
the CAP methods. These partitions are consistent across all methods.

We then draw, uniformly at random, 100 prevalence vectors
$\mathbf{v}_1,\ldots,\mathbf{v}_{100}$ from the unit simplex
$\Delta^{K-1}$. For each prevalence vector $\mathbf{v}_i$, we randomly
extract, with replacement, from $U$ a test set $U_i$ of size
$|U_i|=1000$ whose class prevalence values match $\mathbf{v}_i$. This
protocol, known as the Artificial Prevalence Protocol (APP), is the
standard protocol for simulating PPS in the literature
\citep{Forman:2008kx, Esuli:2023os}.

Since our evaluation is uncertainty-aware, all methods are required to
return both a point estimate and an interval estimate for each test
set. The proposed resampling-based variants (\sqsh, \sqshbs, and
\sqss), the proposed Bayesian variants (\bcappop, \bcapsample,
\bcaphf, and \bcapkdey), and the baselines CBPE and AC provide such intervals natively.  More specifically, the
resampling-based variants return empirical percentile intervals, the
Bayesian variants return posterior credible intervals, while AC and CBPE derive
confidence intervals from the Poisson-binomial distribution induced by
the calibrated confidence scores (AC takes its central
interval, and CBPE its highest-density interval).
For methods that only return point estimates (namely LEAP, QuAcc, and
DoC), we obtain confidence intervals by bootstrap resampling each test
set $U_i$ and taking the empirical $\frac{\alpha}{2}$ and
$(1-\frac{\alpha}{2})$ quantiles of the resulting accuracy estimates;
we return the mean of such samples as their point estimate.

In all experiments, we let each method generate 1,000 estimates. For
re\-sampling-based methods, we draw validation sets $\sigma_j$
such that $|\sigma_j|=|U_i|$. For \sqsh, we generate $m=1,000$ such
sets. For \sqshbs, we generate 1000 bootstrap
prevalence estimates for each experiment using the bootstrap
estimations. For \pq, we first draw $n=10,000$ candidate sets
and then retain the closest $m=\lceil \gamma \,n\rceil$ sets, with
$\gamma=0.1$, thus obtaining $m=1,000$ estimates. Our implementation
of \bcappop, \bcapsample, and \bcaphf\ build on the BayesianCC
implementation of \citet{Ziegler:2024qq}, as implemented in QuaPy,
while our implementation of \bcapkdey\ is based on the implementation
of BayesKDEy(Gau) by \citet{Moreo:2026gm}.  These implementations use
NUTS~\citep{hoffman2014no} as its sampler; we run 500 warm-up
iterations before collecting posterior samples. Unless stated
otherwise, we use uniform priors, i.e., Dirichlet
distributions with all concentration parameters equal to one.

For \bcapkdey, we select the KDE bandwidth $b$ separately for
each dataset--classifier combination using only the labelled
validation set $V$. We evaluate 21 candidate values logarithmically spaced between
0.01 and 1 and choose the one that minimises leave-one-out
classification log-loss. For each validation instance, class
probabilities are computed using densities estimated from
the remaining instances in $V$. The selected bandwidth is
used both in the likelihood and in the conditional class
probabilities for target label sampling.

For the Bayesian methods, we use a tempered posterior, 
in which the likelihood is raised to the power $1/\tau$ while the 
prior is left unchanged. Values $\tau>1$ widens the spread of the posterior samples, while $\tau<1$ narrows it. 
The temperature $\tau$ is chosen independently for every combination of dataset and classifier
among the values $\tau\in\{0.5,1,2,4,8\}$ using exclusively labelled information from the validation set $V$. We
split $V$ into two halves with stratification, fit the method on the
first half at each value of $\tau$, and select the value
$\tau_{\mathrm{cal}}$ that obtains the lowest mean Winkler score 
on 50 calibration sets of 1000 datapoints drawn from the second 
half using APP. The method is then refitted on the whole validation 
data $V$ before evaluation on the test set. For \bcapkdey, the bandwidth selected using the first half of $V$ is retained without further tuning.

As the surrogate quantifier in our resampling-based methods,
we use KDEy\-ML~\citep{Moreo:2025lq}, as implemented in QuaPy.
Our earlier work~\citep{Volpi:2026bk}, which this paper extends,
used PACC~\citep{Bella:2010kx} instead. Additional experiments,
showed that KDEyML often yields
slightly better results for the SQS methods. We omit these results for brevity; the full tables are deferred to Appendix~\ref{app:pacckdey}.

\subsection{Main Results}
\label{sec:experiments:main}

Table~\ref{tab:main_ranks} summarizes the experimental results we have
obtained in terms of average ranks (lower is better), both for AE
and for the Winkler score ($\mathcal{W}$) across all 15 datasets aggregated by
classifier. Full tables with absolute values, in place of average
ranks, can be consulted in Appendix~\ref{app:fulltable}.  CBPE is not
included in this summary because the method is binary-only; we discuss
the results we have obtained for the 5 binary datasets in Appendix~\ref{app:other-baselines}.

\begin{table}
  \setlength{\tabcolsep}{2pt} \centering
  \caption{Evaluation of point estimation (AE) and predicted interval
  quality ($\mathcal{W}$) in terms of macro-averaged ranks; lower
  is better. Boldface indicates the best result for a given row
  and measure; superscript $\dag$ denotes results (if any) that are
  not statistically significantly different from the best one
  according to a Wilcoxon signed-rank test at significance level
  0.05. Cells are colour coded to ease visual inspection, with darker
  green indicating better results. }
  \label{tab:main_ranks}
  \begin{adjustbox}{max width=\textwidth}
    \begin{tabular}{ll*{4}{w{c}{1.30cm}}|*{7}{w{c}{1.30cm}}}
\toprule
 &  & \multicolumn{4}{c|}{Baseline methods} & \multicolumn{7}{c}{Our methods} \\
\cmidrule(l){3-13}
 &  & \multicolumn{1}{c}{\rotatebox{90}{DoC}} & \multicolumn{1}{c}{\rotatebox{90}{QuAcc}} & \multicolumn{1}{c}{\rotatebox{90}{LEAP}} & \multicolumn{1}{c|}{\rotatebox{90}{AC}} & \multicolumn{1}{c}{\rotatebox{90}{\sqsh}} & \multicolumn{1}{c}{\rotatebox{90}{\sqshbs}} & \multicolumn{1}{c}{\rotatebox{90}{\pq}} & \multicolumn{1}{c}{\rotatebox{90}{\bcappop}} & \multicolumn{1}{c}{\rotatebox{90}{\bcapsample}} & \multicolumn{1}{c}{\rotatebox{90}{\bcaphf}} & \multicolumn{1}{c}{\rotatebox{90}{\bcapkdey}} \\
\midrule
\multirow[c]{5}{*}{\rotatebox[origin=c]{90}{$\mathrm{AE}$}} & LR & {\cellcolor[HTML]{FDFEFD}} \color[HTML]{000000} 5.93$^{\dag}$ & {\cellcolor[HTML]{FFFFFF}} \color[HTML]{000000} 8.73\phantom{$^\dag$} & {\cellcolor[HTML]{D0D7BD}} \color[HTML]{000000} \bfseries 4.00\phantom{$^\dag$} & {\cellcolor[HTML]{E6E9DC}} \color[HTML]{000000} 4.93$^{\dag}$ & {\cellcolor[HTML]{D8DDC8}} \color[HTML]{000000} 4.33$^{\dag}$ & {\cellcolor[HTML]{DEE3D1}} \color[HTML]{000000} 4.60$^{\dag}$ & {\cellcolor[HTML]{FCFCFB}} \color[HTML]{000000} 5.87$^{\dag}$ & {\cellcolor[HTML]{FFFFFF}} \color[HTML]{000000} 8.47\phantom{$^\dag$} & {\cellcolor[HTML]{FFFFFF}} \color[HTML]{000000} 7.87\phantom{$^\dag$} & {\cellcolor[HTML]{FFFFFF}} \color[HTML]{000000} 6.20$^{\dag}$ & {\cellcolor[HTML]{E9ECE0}} \color[HTML]{000000} 5.07$^{\dag}$ \\
 & kNN & {\cellcolor[HTML]{FFFFFF}} \color[HTML]{000000} 6.67\phantom{$^\dag$} & {\cellcolor[HTML]{FFFFFF}} \color[HTML]{000000} 8.53\phantom{$^\dag$} & {\cellcolor[HTML]{DBE0CD}} \color[HTML]{000000} 4.47$^{\dag}$ & {\cellcolor[HTML]{F9FAF6}} \color[HTML]{000000} 5.73\phantom{$^\dag$} & {\cellcolor[HTML]{E3E7D8}} \color[HTML]{000000} 4.80$^{\dag}$ & {\cellcolor[HTML]{E9ECE0}} \color[HTML]{000000} 5.07$^{\dag}$ & {\cellcolor[HTML]{FFFFFF}} \color[HTML]{000000} 6.80\phantom{$^\dag$} & {\cellcolor[HTML]{FFFFFF}} \color[HTML]{000000} 7.53\phantom{$^\dag$} & {\cellcolor[HTML]{FFFFFF}} \color[HTML]{000000} 7.40\phantom{$^\dag$} & {\cellcolor[HTML]{F3F4EE}} \color[HTML]{000000} 5.47$^{\dag}$ & {\cellcolor[HTML]{C5CDAE}} \color[HTML]{000000} \bfseries 3.53\phantom{$^\dag$} \\
 & SVM & {\cellcolor[HTML]{FFFFFF}} \color[HTML]{000000} 7.53\phantom{$^\dag$} & {\cellcolor[HTML]{FFFFFF}} \color[HTML]{000000} 8.47\phantom{$^\dag$} & {\cellcolor[HTML]{D3D9C2}} \color[HTML]{000000} 4.13$^{\dag}$ & {\cellcolor[HTML]{FFFFFF}} \color[HTML]{000000} 7.00\phantom{$^\dag$} & {\cellcolor[HTML]{E0E4D3}} \color[HTML]{000000} 4.67$^{\dag}$ & {\cellcolor[HTML]{E9ECE0}} \color[HTML]{000000} 5.07\phantom{$^\dag$} & {\cellcolor[HTML]{FFFFFF}} \color[HTML]{000000} 6.40\phantom{$^\dag$} & {\cellcolor[HTML]{FFFFFF}} \color[HTML]{000000} 7.40\phantom{$^\dag$} & {\cellcolor[HTML]{FFFFFF}} \color[HTML]{000000} 7.27\phantom{$^\dag$} & {\cellcolor[HTML]{E8EBDE}} \color[HTML]{000000} 5.00\phantom{$^\dag$} & {\cellcolor[HTML]{BAC49F}} \color[HTML]{000000} \bfseries 3.07\phantom{$^\dag$} \\
 & MLP & {\cellcolor[HTML]{FAFBF8}} \color[HTML]{000000} 5.80\phantom{$^\dag$} & {\cellcolor[HTML]{FFFFFF}} \color[HTML]{000000} 10.33\phantom{$^\dag$} & {\cellcolor[HTML]{F1F3EB}} \color[HTML]{000000} 5.40$^{\dag}$ & {\cellcolor[HTML]{CFD5BB}} \color[HTML]{000000} 3.93$^{\dag}$ & {\cellcolor[HTML]{F9FAF6}} \color[HTML]{000000} 5.73$^{\dag}$ & {\cellcolor[HTML]{F7F8F4}} \color[HTML]{000000} 5.67$^{\dag}$ & {\cellcolor[HTML]{FFFFFF}} \color[HTML]{000000} 7.80\phantom{$^\dag$} & {\cellcolor[HTML]{FFFFFF}} \color[HTML]{000000} 7.00\phantom{$^\dag$} & {\cellcolor[HTML]{FFFFFF}} \color[HTML]{000000} 6.13\phantom{$^\dag$} & {\cellcolor[HTML]{DDE1CF}} \color[HTML]{000000} 4.53$^{\dag}$ & {\cellcolor[HTML]{C8D0B2}} \color[HTML]{000000} \bfseries 3.67\phantom{$^\dag$} \\
 & RF & {\cellcolor[HTML]{FCFCFB}} \color[HTML]{000000} 5.87\phantom{$^\dag$} & {\cellcolor[HTML]{FFFFFF}} \color[HTML]{000000} 8.20\phantom{$^\dag$} & {\cellcolor[HTML]{EFF2E9}} \color[HTML]{000000} 5.33\phantom{$^\dag$} & {\cellcolor[HTML]{D5DBC4}} \color[HTML]{000000} 4.20\phantom{$^\dag$} & {\cellcolor[HTML]{E4E8DA}} \color[HTML]{000000} 4.87$^{\dag}$ & {\cellcolor[HTML]{EBEDE3}} \color[HTML]{000000} 5.13$^{\dag}$ & {\cellcolor[HTML]{FFFFFF}} \color[HTML]{000000} 6.00\phantom{$^\dag$} & {\cellcolor[HTML]{FFFFFF}} \color[HTML]{000000} 8.80\phantom{$^\dag$} & {\cellcolor[HTML]{FFFFFF}} \color[HTML]{000000} 8.33\phantom{$^\dag$} & {\cellcolor[HTML]{FFFFFF}} \color[HTML]{000000} 6.27\phantom{$^\dag$} & {\cellcolor[HTML]{B9C29D}} \color[HTML]{000000} \bfseries 3.00\phantom{$^\dag$} \\
\midrule
\multirow[c]{5}{*}{\rotatebox[origin=c]{90}{$\mathcal{W}$}} & LR & {\cellcolor[HTML]{FFFFFF}} \color[HTML]{000000} 7.73\phantom{$^\dag$} & {\cellcolor[HTML]{FFFFFF}} \color[HTML]{000000} 9.20\phantom{$^\dag$} & {\cellcolor[HTML]{FFFFFF}} \color[HTML]{000000} 7.13\phantom{$^\dag$} & {\cellcolor[HTML]{FFFFFF}} \color[HTML]{000000} 6.47\phantom{$^\dag$} & {\cellcolor[HTML]{F7F8F4}} \color[HTML]{000000} 5.67$^{\dag}$ & {\cellcolor[HTML]{D8DDC8}} \color[HTML]{000000} 4.33$^{\dag}$ & {\cellcolor[HTML]{E4E8DA}} \color[HTML]{000000} 4.87$^{\dag}$ & {\cellcolor[HTML]{FFFFFF}} \color[HTML]{000000} 6.67\phantom{$^\dag$} & {\cellcolor[HTML]{FFFFFF}} \color[HTML]{000000} 6.20\phantom{$^\dag$} & {\cellcolor[HTML]{D2D8C0}} \color[HTML]{000000} 4.07$^{\dag}$ & {\cellcolor[HTML]{C8D0B2}} \color[HTML]{000000} \bfseries 3.67\phantom{$^\dag$} \\
 & kNN & {\cellcolor[HTML]{FFFFFF}} \color[HTML]{000000} 8.53\phantom{$^\dag$} & {\cellcolor[HTML]{FFFFFF}} \color[HTML]{000000} 8.47\phantom{$^\dag$} & {\cellcolor[HTML]{FFFFFF}} \color[HTML]{000000} 7.80\phantom{$^\dag$} & {\cellcolor[HTML]{FFFFFF}} \color[HTML]{000000} 7.00\phantom{$^\dag$} & {\cellcolor[HTML]{FDFEFD}} \color[HTML]{000000} 5.93\phantom{$^\dag$} & {\cellcolor[HTML]{D6DCC6}} \color[HTML]{000000} 4.27$^{\dag}$ & {\cellcolor[HTML]{EEF0E7}} \color[HTML]{000000} 5.27\phantom{$^\dag$} & {\cellcolor[HTML]{FFFFFF}} \color[HTML]{000000} 6.40\phantom{$^\dag$} & {\cellcolor[HTML]{F7F8F4}} \color[HTML]{000000} 5.67\phantom{$^\dag$} & {\cellcolor[HTML]{D0D7BD}} \color[HTML]{000000} 4.00$^{\dag}$ & {\cellcolor[HTML]{B1BC92}} \color[HTML]{000000} \bfseries 2.67\phantom{$^\dag$} \\
 & SVM & {\cellcolor[HTML]{FFFFFF}} \color[HTML]{000000} 9.07\phantom{$^\dag$} & {\cellcolor[HTML]{FFFFFF}} \color[HTML]{000000} 7.80\phantom{$^\dag$} & {\cellcolor[HTML]{FFFFFF}} \color[HTML]{000000} 7.27\phantom{$^\dag$} & {\cellcolor[HTML]{FFFFFF}} \color[HTML]{000000} 7.53\phantom{$^\dag$} & {\cellcolor[HTML]{FCFCFB}} \color[HTML]{000000} 5.87\phantom{$^\dag$} & {\cellcolor[HTML]{D0D7BD}} \color[HTML]{000000} 4.00$^{\dag}$ & {\cellcolor[HTML]{E8EBDE}} \color[HTML]{000000} 5.00\phantom{$^\dag$} & {\cellcolor[HTML]{FFFFFF}} \color[HTML]{000000} 6.60\phantom{$^\dag$} & {\cellcolor[HTML]{FFFFFF}} \color[HTML]{000000} 6.13\phantom{$^\dag$} & {\cellcolor[HTML]{D0D7BD}} \color[HTML]{000000} 4.00$^{\dag}$ & {\cellcolor[HTML]{B3BD94}} \color[HTML]{000000} \bfseries 2.73\phantom{$^\dag$} \\
 & MLP & {\cellcolor[HTML]{FFFFFF}} \color[HTML]{000000} 7.47\phantom{$^\dag$} & {\cellcolor[HTML]{FFFFFF}} \color[HTML]{000000} 9.33\phantom{$^\dag$} & {\cellcolor[HTML]{FFFFFF}} \color[HTML]{000000} 7.67\phantom{$^\dag$} & {\cellcolor[HTML]{F7F8F4}} \color[HTML]{000000} 5.67\phantom{$^\dag$} & {\cellcolor[HTML]{FFFFFF}} \color[HTML]{000000} 6.40\phantom{$^\dag$} & {\cellcolor[HTML]{E8EBDE}} \color[HTML]{000000} 5.00$^{\dag}$ & {\cellcolor[HTML]{FFFFFF}} \color[HTML]{000000} 6.07\phantom{$^\dag$} & {\cellcolor[HTML]{FAFBF8}} \color[HTML]{000000} 5.80$^{\dag}$ & {\cellcolor[HTML]{ECEFE5}} \color[HTML]{000000} 5.20$^{\dag}$ & {\cellcolor[HTML]{C4CCAC}} \color[HTML]{000000} \bfseries 3.47\phantom{$^\dag$} & {\cellcolor[HTML]{CFD5BB}} \color[HTML]{000000} 3.93$^{\dag}$ \\
 & RF & {\cellcolor[HTML]{FFFFFF}} \color[HTML]{000000} 8.00\phantom{$^\dag$} & {\cellcolor[HTML]{FFFFFF}} \color[HTML]{000000} 7.93\phantom{$^\dag$} & {\cellcolor[HTML]{FFFFFF}} \color[HTML]{000000} 7.53\phantom{$^\dag$} & {\cellcolor[HTML]{FFFFFF}} \color[HTML]{000000} 6.47\phantom{$^\dag$} & {\cellcolor[HTML]{FFFFFF}} \color[HTML]{000000} 6.27\phantom{$^\dag$} & {\cellcolor[HTML]{DEE3D1}} \color[HTML]{000000} 4.60$^{\dag}$ & {\cellcolor[HTML]{EEF0E7}} \color[HTML]{000000} 5.27$^{\dag}$ & {\cellcolor[HTML]{FFFFFF}} \color[HTML]{000000} 7.13\phantom{$^\dag$} & {\cellcolor[HTML]{FCFCFB}} \color[HTML]{000000} 5.87\phantom{$^\dag$} & {\cellcolor[HTML]{D5DBC4}} \color[HTML]{000000} 4.20$^{\dag}$ & {\cellcolor[HTML]{B3BD94}} \color[HTML]{000000} \bfseries 2.73\phantom{$^\dag$} \\
\bottomrule
\end{tabular}

  \end{adjustbox}
\end{table}

The results show that \bcapkdey\ is the most competitive method for
CAP, both in terms of point estimation and uncertainty quantification.
It obtains the best average rank, or a comparable one in a
statistically significant sense, on all classifiers for both metrics.
The full results in Appendix~\ref{app:fulltable} (Tables~\ref{tab:main_results_ae} and~\ref{tab:main_results_w}) show that it is competitive (achieving the best result or not differing significantly from it) in 40 of the 75 classifier–dataset combinations for AE and 37 for Winkler score.

Concerning the resampling-based variants, the best performing one is
\sqshbs\ in terms of Winkler score.  \sqsh\ performs on a par
with \sqshbs\ in terms of point estimation but
systematically worse in terms of interval quality, thus suggesting
that the bootstrap resampling effectively accounts for the uncertainty
arising from finite-sample information available in validation data.
On the other side, \sqss\ exhibits worse results in both fronts.  With
respect to \sqsh, though, \sqss\ performs slightly better in terms of
interval quality, thereby suggesting that the mechanism of approximate
matching is successfully taking into account the uncertainty resulting
from systematic deviations of target prevalence estimates produced by the surrogate quantifier.  However,
the approximate matching mechanism implemented by \sqss\ comes at the
cost of sacrificing part of the available labelled data.  This creates
a trade-off between interval quality and point estimation accuracy;
indeed, \sqsh\ obtains better results in terms of AE.
\sqss\ depends on the choice of different hyperparameters (namely, the
distance used for the approximate matching, the number of generated
candidates, and the fraction of selected samples).  In additional experiments exploring these combinations, we found no substantial differences in either AE or Winkler score. We therefore omit the detailed results for brevity.

Among the baselines, LEAP and AC achieve the lowest point-estimation errors, but neither provides competitive interval quality. Their intervals represent different sources of uncertainty: the bootstrap used for LEAP captures variation under resampling of the target data while keeping the fitted model fixed, whereas AC derives intervals from a Poisson-binomial model conditional on estimated probabilities of correct classification. Neither construction automatically accounts for uncertainty in the quantities learned from validation data or for systematic estimation errors, which may contribute to the observed limitations in interval quality.

\begin{figure}[t!]
  \centering
  \includegraphics[width=0.92\linewidth]{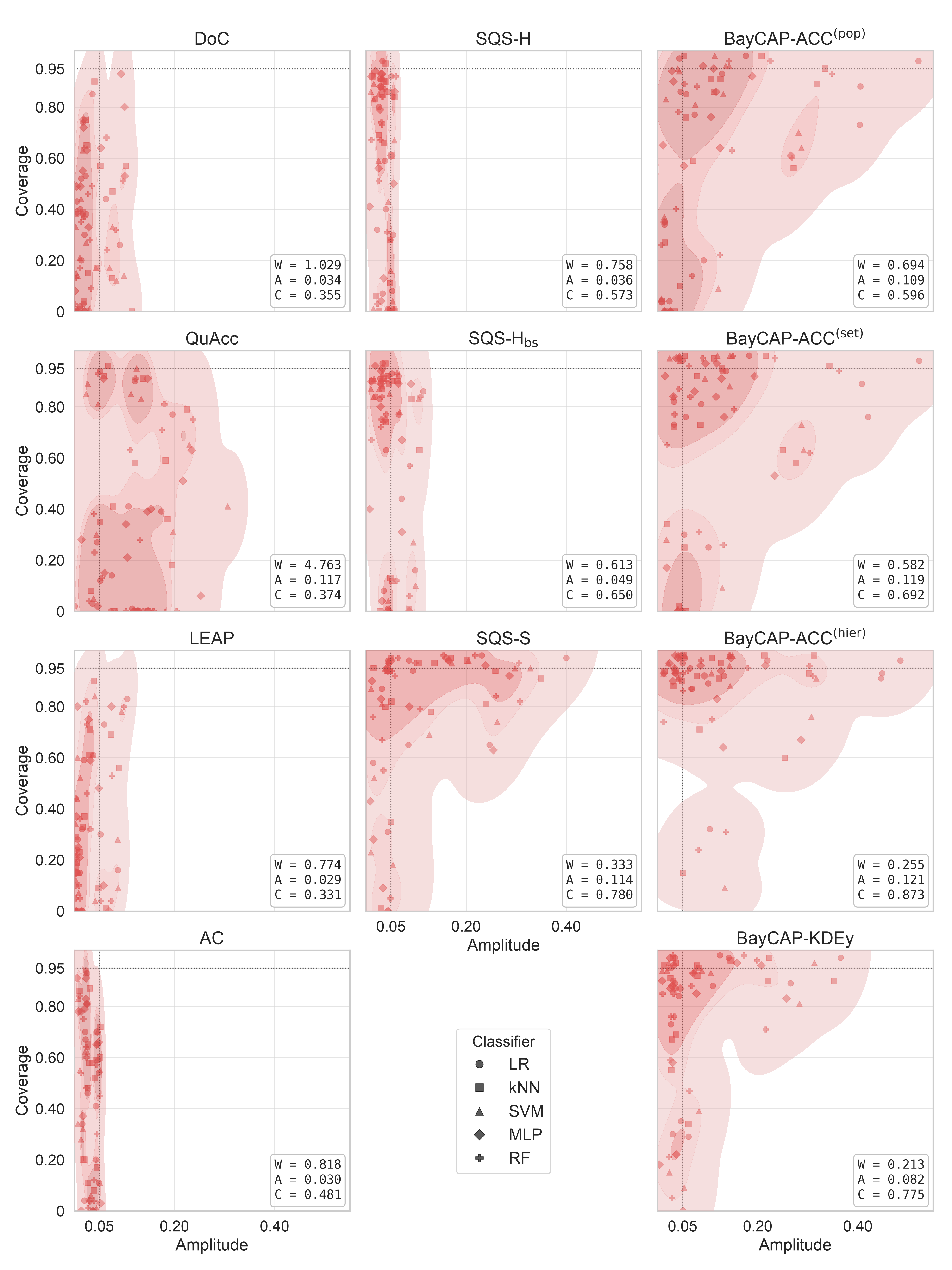}
 \caption{
 Relationship between coverage and amplitude across different methods. 
 Each point represents the average amplitude (x-axis) and coverage 
 (y-axis)
 obtained by one CAP method on one classifier-dataset combination across
 the 100 test sets generated via APP.
 Facets correspond to CAP methods, 
 and markers distinguish the target classifier algorithms. 
 The shaded
 regions represent density estimate of the points. The horizontal dotted line marks the nominal coverage
 level 0.95, while the vertical dotted line marks a reference
 amplitude value established at 0.05. Points close to the intersection
 of both lines are desirable. }
 \label{fig:amplitude_vs_coverage}
\end{figure}

\subsubsection{Interval quality assessment}
The Winkler score provides a convenient criterion for evaluating interval quality by balancing interval width against penalties for failing to cover the true value.
Figure~\ref{fig:amplitude_vs_coverage} provides a complementary view
of the quality of the interval estimates by relating their amplitude (x-axis)
to their coverage (y-axis). 
Full numeric tables of coverage and amplitude obtained on each combination are reported in Table~\ref{tab:coverage_amplitude} in Appendix~\ref{app:fulltable}. %
Intuitively, a good CAP method should prevalently generate intervals close to
the upper-left corner, i.e., intervals of low amplitude and high coverage.

Concerning the baseline methods, DoC, LEAP, and AC tend to produce intervals
with relatively small amplitude, but their coverage is typically far below the nominal 0.95 level. 
QuAcc exhibits the same under-coverage tendency, while also
producing intervals with larger amplitudes. 
Overall, this indicates that the bootstrap intervals are generally not well calibrated.

Among the resampling-based approaches, \sqsh\ produces narrow intervals (mean width \(\mathcal{A}=0.035\)), but often achieves low coverage. Compared with \sqsh, the bootstrap variant \sqshbs\ improves the mean Winkler score (0.674 vs. 0.823), trading greater width (0.049 vs. 0.035) for higher coverage (0.641 vs. 0.565). Nevertheless, many combinations remain in the lower-left corner of the plot. Coverage reaches at least 0.90 in 22 of the 75 combinations, compared with 16 for \sqsh.

The \sqss\ variant places more combinations in the upper part of the plot. Compared with \sqshbs, it achieves higher mean coverage (0.782 vs. 0.641), but with wider intervals (0.117 vs. 0.049). It reaches coverage of at least 0.90 in 42 combinations, although coverage falls below 0.50 in 11, with particularly poor results on \textsf{mammographic} and \textsf{tictactoe}.

The Bayesian approaches display a different behaviour. 
\bcaphf\ returns narrower intervals than \bcapsample\ on 40 of
the 75 combinations, and reaches a coverage of at least 0.90 on 56 of
them, against 31 for \bcapsample.
Both \bcaphf\ and \bcapkdey\ succeed in concentrating most of the intervals in the upper-left corner; the former tends to perform slightly better in terms of coverage, while the latter favours amplitude. 
\bcapkdey\ returns narrower intervals, with a coverage of at least 0.90 on 36 combinations, although its coverage drops below 0.50 on 13 combinations, including all five involving \textsf{mammographic}.
Overall, \bcapkdey\ seems to display the better balance between both quantities when simultaneously assessed via Winkler scores, yet there is substantial room for improvement in terms of coverage.

As a final note, it is worth mentioning that Bayesian approaches are 
natively able to calibrate the spread of their outputs via tempering 
and the results we have discussed above do indeed use the temperature selected on validation (Section~\ref{sec:evaluationprotocols}).
We also conducted an ablation study to measure the effect of 
tempering on our best method, \bcapkdey, by comparing its 
tempered version with the same method at default $\tau=1$; detailed results are in Table~\ref{tab:tempering} of Appendix~\ref{sec:temperingablation}.
These results indicate that tempering improves the interval quality of \bcapkdey\ in terms of Winkler score in 76\% of the cases; 
the selected temperature is larger than the default value $\tau=1$ in most combinations, thus indicating 
the untempered posterior generally yields too narrow intervals. 

\subsubsection{Performance across levels of prior probability shift}

\begin{figure}[t!]
  \centering
  \includegraphics[width=\linewidth]{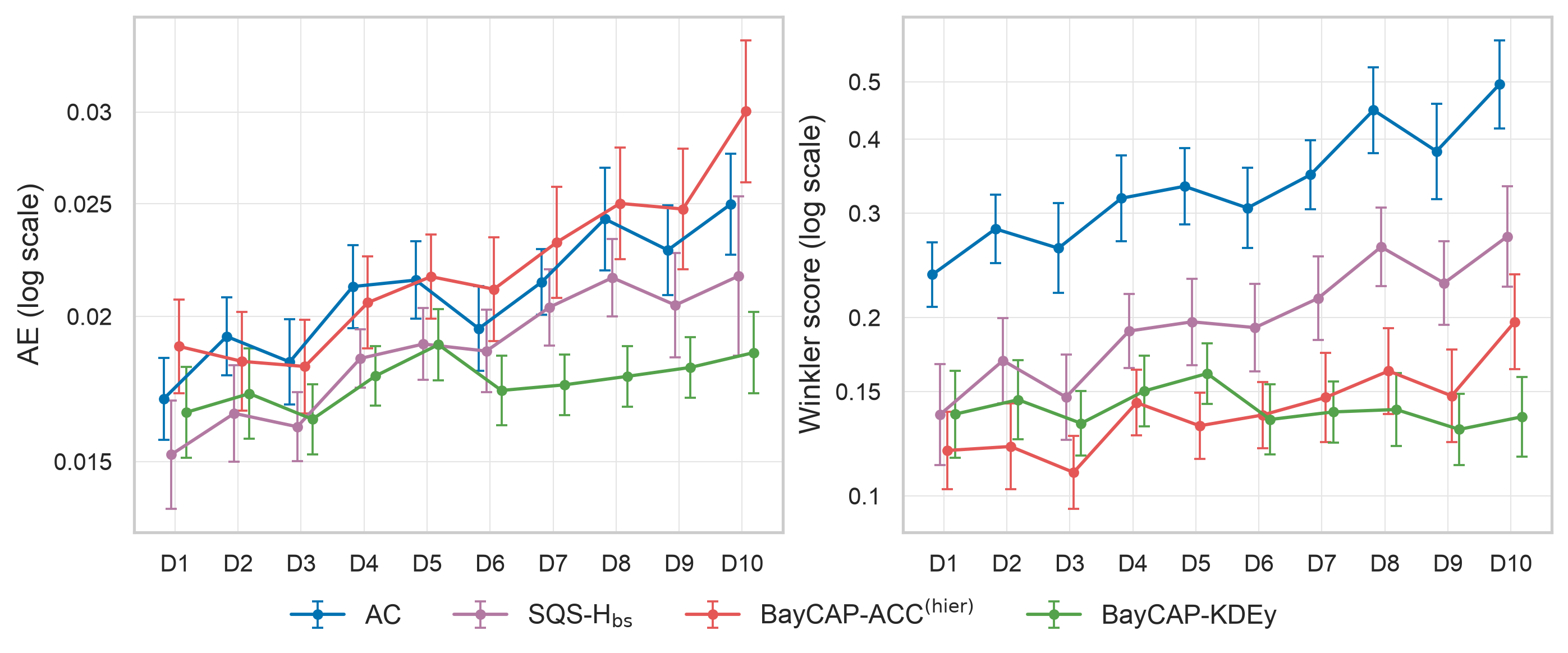}
    \caption{Mean AE (left) and mean Winkler score (right) for
    AC, \sqshbs, \bcaphf, and \bcapkdey\ across deciles of prior
    probability shift, for vanilla accuracy. Shift is measured
    as the mean absolute difference between training and test
    class prevalences. Deciles are defined within each
    dataset--classifier combination, from D1 (the 10\% least
    shifted test sets) to D10 (the 10\% most shifted).
    Results are first averaged over the five classifiers within
    each dataset, then aggregated across the 15 datasets using
    the geometric mean. Axes are logarithmic. Error bars show
    $\pm1$ standard error across datasets after removing
    dataset-specific mean levels.}
  \label{fig:shiftprofile}
\end{figure}

Figure~\ref{fig:shiftprofile} analyses point-estimation accuracy
and interval quality across levels of prior probability shift.
For the sake of readability, we focus on a selection of representative methods, including the best baseline (AC), the best resampling-based variant (\sqshbs), and the two best Bayesian variants (\bcaphf\ and \bcapkdey). AE generally
increases with shift, but the deterioration is less pronounced
for \bcapkdey. Its Winkler score also remains relatively stable,
whereas those of the other methods tend to increase.
AC and \bcaphf\ achieve similar point-estimation accuracy,
but AC produces markedly higher Winkler scores, whereas
those of \bcaphf\ are comparable to those of the best-performing
method, \bcapkdey. Besides, \sqshbs\ achieves the second-best
point-estimation accuracy, but its interval quality tends
to deteriorate as shift increases.

\subsection{Informative priors on the target prevalence}
\label{sec:priorresults}

\begin{figure}[t!]
  \centering
  \subfloat[BPP protocol (balanced): test class distributions drawn from
  $\mathrm{Dir}(10\cdot\mathbf{1}_K)$. Bayesian methods are tested with wrong prior ($\mathrm{Dir}(\frac{1}{3}\mathbf{1}_K)$), uniform prior ($\mathrm{Dir}(\mathbf{1}_K)$), and aligned prior ($\mathrm{Dir}(3\cdot\mathbf{1}_K)$), from left to right. \label{fig:priors:bpp}]{%
  \includegraphics[width=\linewidth]{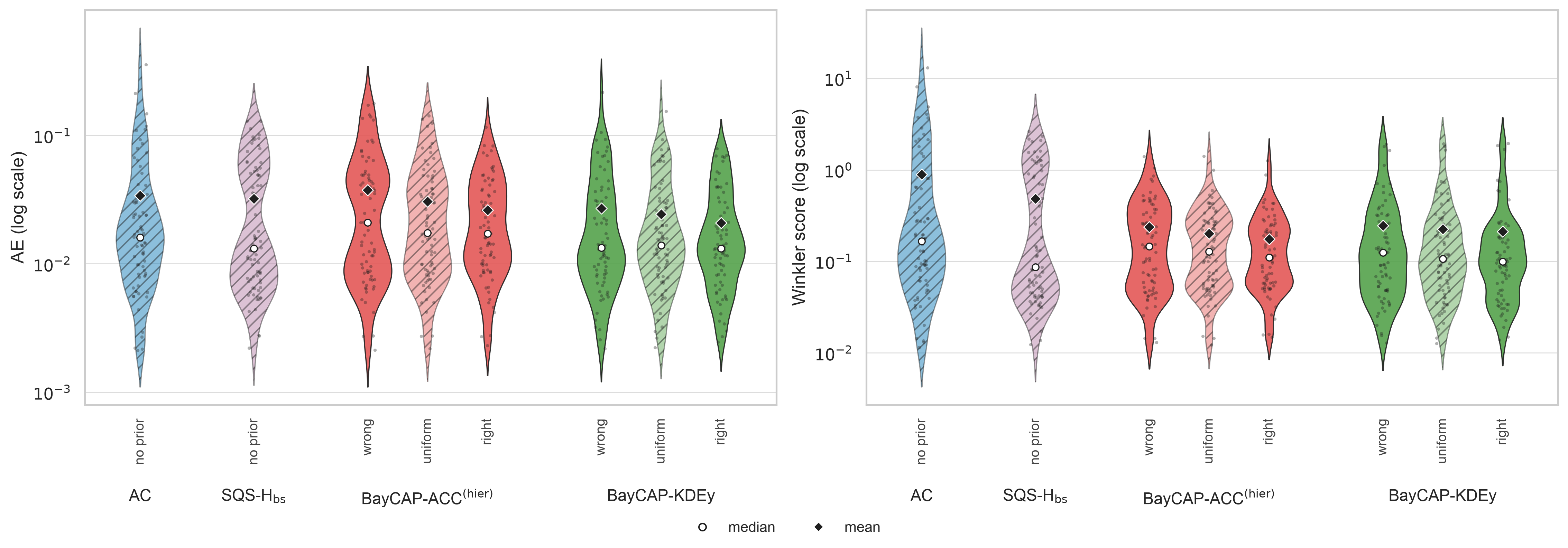}}\\[1ex]
  \subfloat[
  IPP protocol (imbalanced): test class distributions drawn from
  $\mathrm{Dir}(\frac{1}{10}\cdot\mathbf{1}_K)$. Bayesian methods are tested with wrong prior ($\mathrm{Dir}(3\cdot\mathbf{1}_K)$), uniform prior ($\mathrm{Dir}(\mathbf{1}_K)$), and aligned prior ($\mathrm{Dir}(\frac{1}{3}\cdot\mathbf{1}_K)$), from left to right.
  \label{fig:priors:ipp}]{%
  \includegraphics[width=\linewidth]{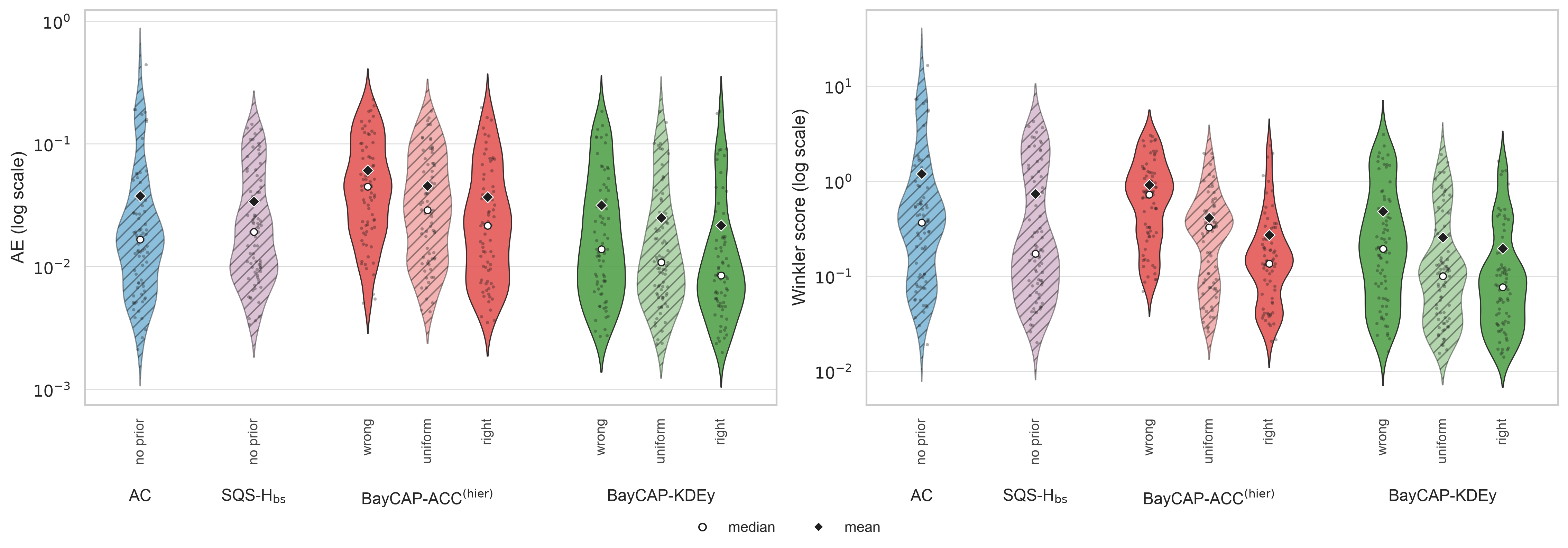}}
  \caption{Violin-plot distributions over the 75 combinations of dataset
  and classifier for mean AE (left) and Winkler score
  (right) across the 100 test sets of each combination (log scale),
  for vanilla accuracy. Hatched
  violins represent configurations without informative prior information.}
  \label{fig:priors}
\end{figure}

One of the fundamental advantages of Bayesian methods lies in their
ability to incorporate prior knowledge that may be available in
certain applications.  This characteristic is not observable in the
main experiments of Section~\ref{sec:experiments:main} where the priors were
set to be uniform in all cases.  In this experiment, we simulate two
differently characterised scenarios and analyse the extent to which
using priors that are either aligned or misaligned with the target
prevalence distribution, affects the point estimate and the interval
quality. 
For this experiment, we focus on a selection of methods, including the best Bayesian variants \bcaphf\ and \bcapkdey. We also include the best baseline (AC) and the best resampling-based variant (\sqshbs) which, although cannot benefit from prior knowledge, serve as reference methods.

Specifically, we vary the prior on the target prevalence vector
$\pi^Q$. To evaluate its effect beyond the uniform prevalence
distribution used in APP, we consider two alternative sampling
protocols. The \emph{balanced prevalence
protocol} (BPP) draws vectors from
$\mathrm{Dir}(10\cdot\mathbf{1}_K)$, concentrating them around the
barycentre of the simplex and favouring relatively balanced class
distributions. By contrast, the \emph{imbalanced prevalence protocol}
(IPP) draws vectors from
$\mathrm{Dir}(\frac{1}{10}\cdot\mathbf{1}_K)$, favouring sparse class
distributions near the boundary of the simplex.  For each dataset and protocol, we draw 100 prevalence
vectors and generate a test sample $U_i$ of size $1000$ for each
vector, matching its prevalences.  All methods are
evaluated on the same test samples.

For each protocol, we evaluate the Bayesian variants with three priors
on $\pi^Q$: a uniform baseline prior, $\mathrm{Dir}(\mathbf{1}_K)$; a
prior favouring balanced prevalences,
$\mathrm{Dir}(3\cdot\mathbf{1}_K)$; and a prior favouring imbalanced
prevalences, $\mathrm{Dir}(\frac{1}{3}\cdot\mathbf{1}_K)$.  Note that
the balanced prior is aligned with BPP and misaligned with IPP,
whereas the imbalanced prior is aligned with IPP and misaligned with
BPP.  The aligned priors favour the same type of class distribution as
the corresponding protocol, but are less extreme. They therefore
represent partial knowledge about the prevalence distribution rather
than exact knowledge of the generating distribution, i.e., the
pre-experimental knowledge is informative but does not render the problem
trivial.

Figure~\ref{fig:priors} shows the results we have obtained for
the BPP protocol (a) and the IPP protocol (b),
both in terms of AE (left panels) and Winkler scores (right
panels). Each panel displays the violin-plot distributions of the
scores for a selection of methods. 
For each Bayesian method, the violins show results under the
misaligned, uniform, and aligned priors, from left to right.
AC and \sqshbs, which take no prior, are run once on
each group of test sets, as references.

These results show some interesting findings. For the BPP protocol there is no evident differences among the methods. This may be expected since BPP tends to produce relatively balanced test distributions, which are often easier to predict for the quantifiers, making the accuracy predictions become more reliable. Still, \bcaphf\ seems to slightly benefit, both in terms of point-estimation accuracy and interval quality, from the aligned prior. No comparable improvement is apparent for \bcapkdey\
under BPP, though. Under IPP, however, the benefit of the aligned prior
is more pronounced for the Bayesian methods, suggesting that prior
information is more useful when target class distributions
are strongly imbalanced, which often represents a more challenging case study.

\subsection{Sizes of the test set and of the validation set}
\label{sec:sizeresults}

\begin{figure}[t!]
  \centering
  \subfloat[\modified{Performance variation as a function of the size of the test set $U$.}\label{fig:sizes:u}]{%
  \includegraphics[width=0.76\linewidth]{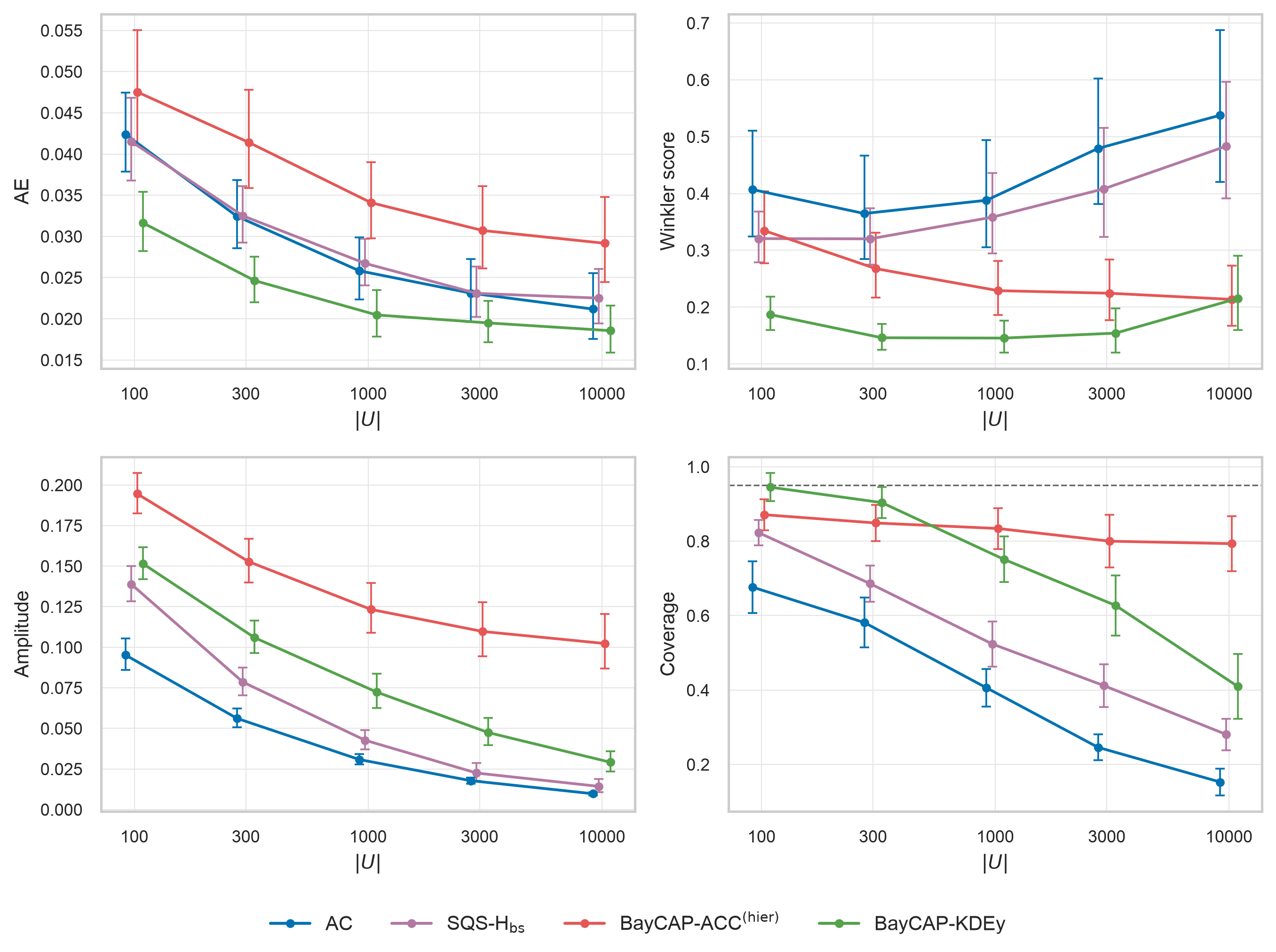}}\\[1ex]
  \subfloat[\modified{Performance variation as a function of the size of the validation set $V$.}\label{fig:sizes:v}]{%
  \includegraphics[width=0.76\linewidth]{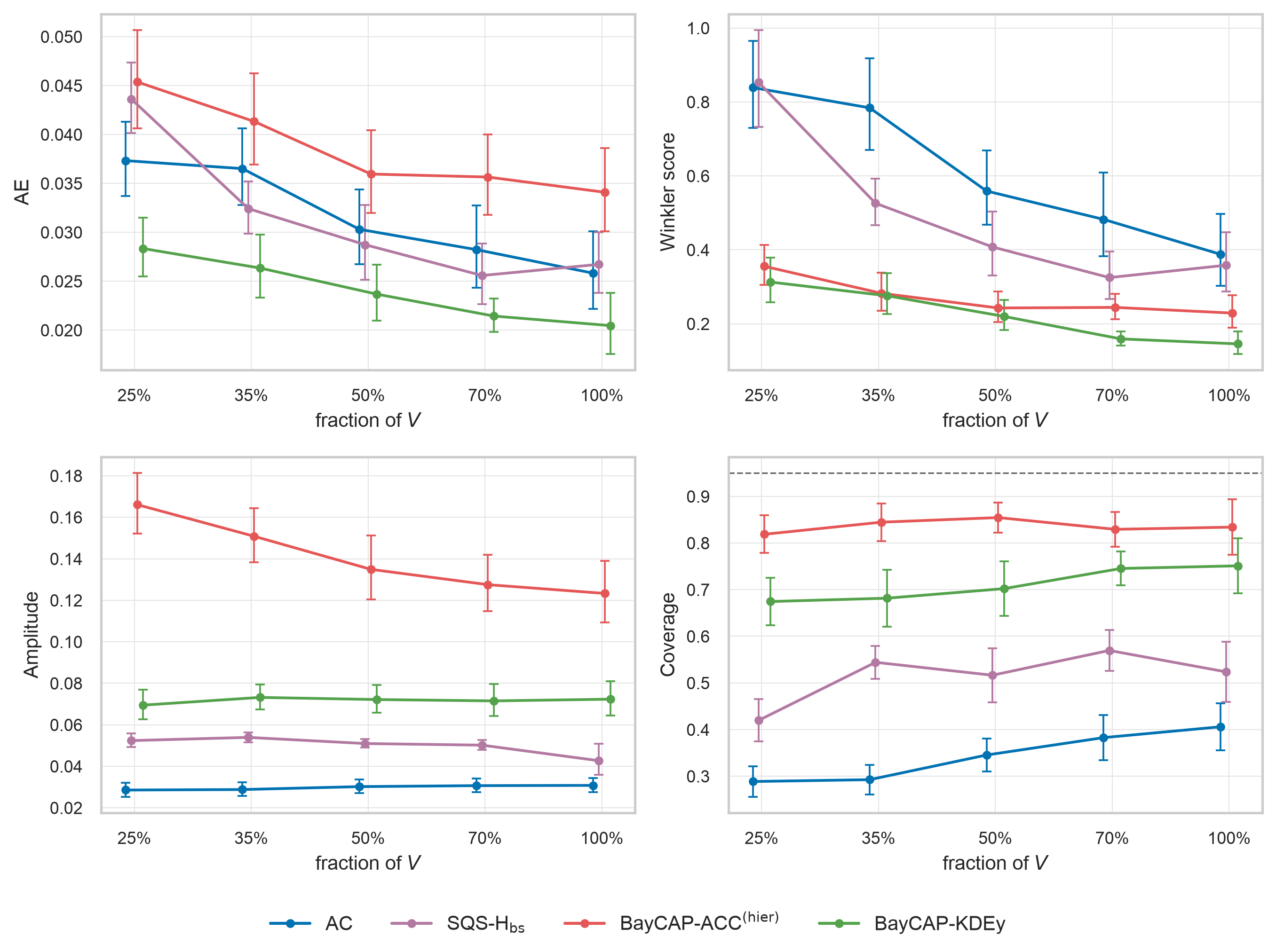}}
  \caption{Mean AE and Winkler score (top panels), and mean
  amplitude and coverage (bottom panels), for logistic regression
  evaluated in terms of vanilla accuracy, as functions of the size of
  the test set (a) and of the validation set (b). 
  For AE, Winkler score, and interval width, we report geometric
means across datasets to reduce the influence of datasets with
large scores. %
For coverage, we report arithmetic means
to summarise the average proportion of test samples covered
across datasets.
  The dashed line marks the nominal coverage 0.95. Bars are $\pm1$ standard error
  over the datasets, after removing the average level of each dataset;
  points are slightly offset horizontally at each sample size
  to improve the visibility of the error bars.}  
  \label{fig:sizes}
\end{figure}
\begin{figure}[t!]
  \centering
  \includegraphics[width=\linewidth]{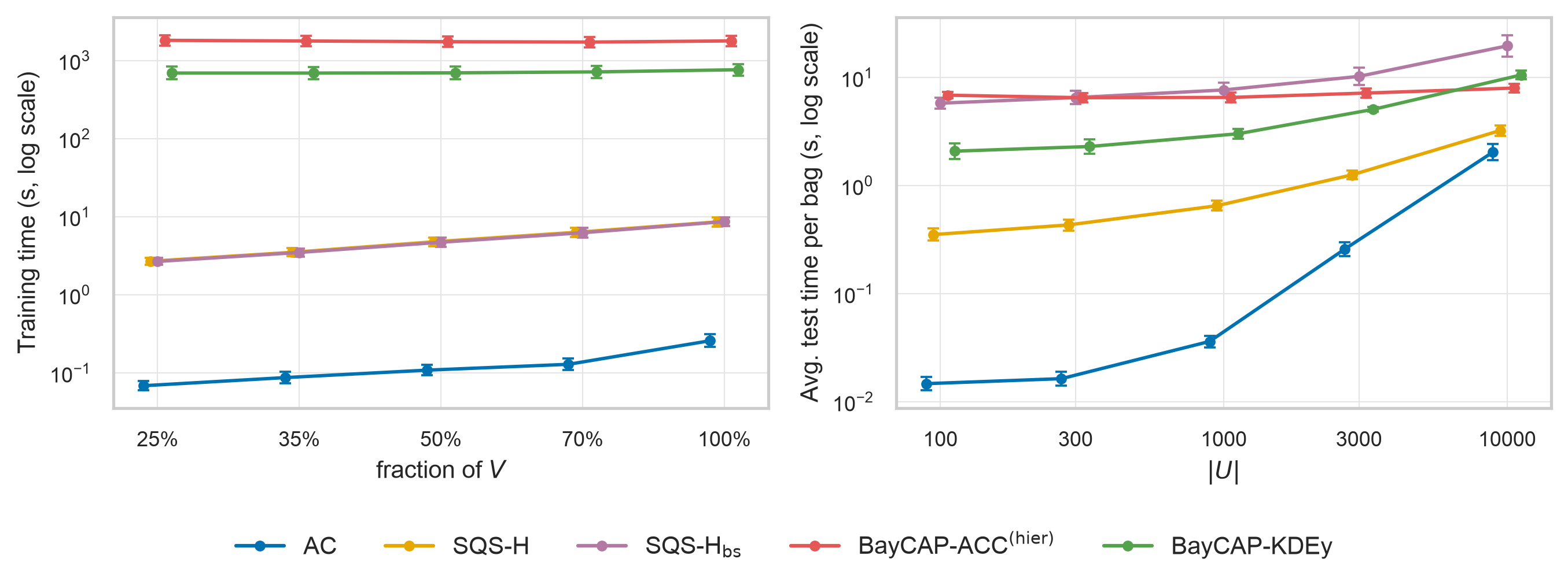}
  \caption{Training time as a function of available validation data (left) and inference time as a function of test set size.
  Time is reported in seconds on a logarithmic scale. Bars represent $\pm1$ standard error
  over the datasets, after removing the average level of each
  dataset.}
  \label{fig:times}
\end{figure}

We analyse how the sizes of the labelled validation set and the
unlabelled target sample affect performance, focusing on AC,
\sqshbs, \bcaphf, and \bcapkdey, as before.
To reduce computational cost, we only use logistic regression as the
target classifier and replace APP with three prevalence vectors
fixed for each dataset: the uniform vector, a single draw from
$\mathrm{Dir}(\mathbf{1}_K)$, and a vector assigning prevalence
$0.9$ to the rarest class in the full validation set and
$0.1/(K-1)$ to each remaining class.
For each prevalence vector and target sample size, we generate
30 test samples by sampling with replacement within each class-specific partition of the test data. The same test samples are used
across all methods and validation-set configurations.

Figure~\ref{fig:sizes} shows performance metrics (AE, Winkler score, amplitude and coverage) as functions of target sample size (a)
and validation-set size (b). In (a),
we vary $|U|\in\{100,300,1000,3000,10000\}$ while keeping
the full validation set; in (b), we use stratified
subsamples of $V$ while keeping $|U|=1000$.
The classifier is trained once on $L$ and remains fixed
throughout these experiments.

Point-estimation error (AE) generally decreases as more data
become available, whether through larger test samples or
larger validation sets. However, as the target sample size
increases, the Winkler score of most methods deteriorates,
with \bcaphf\ being the exception.
Examining interval width and coverage shows that the intervals
become narrower while coverage declines for all methods except
\bcaphf. This pattern indicates increasing overconfidence as
$|U|$ grows: the intervals become more concentrated without
adequately accounting for the remaining estimation error.
The coverage of \bcaphf\ is more stable across test sample
sizes than that of \bcapkdey. This suggests investigating
whether temperature calibration tailored to test sample
size can improve the interval quality of \bcapkdey, something we defer to future work.

Concerning variations in validation size, all methods display a rather expected behaviour: 
as the validation-set size increases, all methods generally
show lower point-estimation error and improved interval quality.
Examining interval width separately, \bcaphf, which produces
the widest intervals, achieves the largest reduction
in width as more validation data become available. Improvements
in coverage appear comparable across methods, although all remain below the nominal value 95\%.

Figure~\ref{fig:times} shows how training time scales with
validation-set size and inference time with target sample size.
In this case, we also include
\sqsh\ to show the cost of the bootstrap of \sqshbs.
The Bayesian variants are the slowest overall, particularly
during training: they require approximately two orders of
magnitude more time than \sqshbs\ and three orders of magnitude
more than AC, the fastest method. This training cost is largely due to temperature calibration, which requires repeated inference
on 50 calibration samples generated using APP.
\sqsh\ and \sqshbs\ have the same training cost, since
they only train the quantifier on $V$; at test time, \sqsh\ is
about one order of magnitude faster, since it queries the
quantifier once on $U$ rather than on each of the $m=1000$ bootstrap
resamples of $U$.
All experiments were run on CPU only, including the
posterior sampling of the Bayesian methods, on a server with 128 cores, 
with several tasks running in parallel.

These results show that both the resampling-based and Bayesian
methods incur substantial computational costs. This overhead
may however be acceptable in most realistic applicative scenarios, where training is carried out offline and performance is assessed periodically on temporal batches of unlabelled data. In different contexts, though, when frequent updates or low latency are required, other alternatives may be preferable.

\section{Conclusion}
\label{sec:conclusion}

In this paper, we have addressed classifier accuracy prediction under
prior probability shift from an uncertainty-aware perspective. We have
proposed two family of methods (resampling-based and Bayesian) that natively provide both
point estimates of classifier performance and interval estimates
around them. Our empirical comparison with existing CAP methods shows
that the Bayesian variant \bcapkdey\ is the most effective among the evaluated methods, both in
terms of point-estimation accuracy and uncertainty assessment.

This paper represents, to the best of our knowledge,
the first Bayesian approach to CAP. 
Throughout a series of refinements, we have investigated mechanisms to incorporate different sources of variability in the model, including the uncertainty arising from finite-sample test realisations, the uncertainty over the prior distributions, and the uncertainty of the individual classifier soft outputs which altogether have resulted in improved performance.
The Bayesian
formulation offers additional flexibility with respect to other competitors, including the possibility of incorporating informative priors and the possibility of calibrating posterior uncertainty through tempering. Our experiments reveal these aspects do indeed contribute to improve the performance.
This superiority in performance does, however, come at a higher computational cost with respect to previous baselines from the literature. The same experiments also seem to indicate that there is room for improvement with respect to the calibration of the intervals in terms of amplitude and coverage, something we plan to address in future work.

Our paper only covers the specific setting of PPS, where the invariance of the class-conditional distributions is required for estimating performance without target labels. Our uncertainty estimates are conditional on this assumption, and do not account for its violation.
In future
work, we plan to investigate this direction, as well as to extend
the analysis to other distributional assumptions characteristic of other types of dataset shift, including covariate shift and join sparse shift.

\bibliographystyle{spbasic}\bibliography{Fabrizio,Lorenzo,Alejandro}

\clearpage
\newpage
\appendix

\section{Full Table of Results}
\label{app:fulltable}

\begin{table}[htbp]
  \setlength{\tabcolsep}{6pt} \centering
  \sisetup{uncertainty-mode=separate, reset-text-series=false,
    text-series-to-math=true, propagate-math-font=true}%
  \caption{ Results of the CAP experiments in terms of AE\modified{, for vanilla accuracy}. }
  \label{tab:main_results_ae}
  \begin{adjustbox}{max width=\textwidth, max totalheight=0.95\textheight}
\begin{tabular}{llcccc|ccccccc}
\toprule
 &  & \multicolumn{11}{c}{$\mathrm{AE}$} \\
\cmidrule(l){3-13}
 &  & \multicolumn{4}{c|}{Baseline methods} & \multicolumn{7}{c}{Our methods} \\
\cmidrule(l){3-13}
 &  & \multicolumn{1}{c}{\rotatebox{90}{DoC}} & \multicolumn{1}{c}{\rotatebox{90}{QuAcc}} & \multicolumn{1}{c}{\rotatebox{90}{LEAP}} & \multicolumn{1}{c|}{\rotatebox{90}{AC}} & \multicolumn{1}{c}{\rotatebox{90}{\sqsh}} & \multicolumn{1}{c}{\rotatebox{90}{\sqshbs}} & \multicolumn{1}{c}{\rotatebox{90}{\pq}} & \multicolumn{1}{c}{\rotatebox{90}{\bcappop}} & \multicolumn{1}{c}{\rotatebox{90}{\bcapsample}} & \multicolumn{1}{c}{\rotatebox{90}{\bcaphf}} & \multicolumn{1}{c}{\rotatebox{90}{\bcapkdey}} \\
\midrule
\multirow[c]{15}{*}{LR} & \textsf{spambase} & {\cellcolor[HTML]{F5F6F1}} \color[HTML]{000000} 0.014 & {\cellcolor[HTML]{FFFFFF}} \color[HTML]{000000} 0.033 & {\cellcolor[HTML]{CBD2B5}} \color[HTML]{000000} \bfseries 0.006 & {\cellcolor[HTML]{C5CDAD}} \color[HTML]{000000} \bfseries 0.005 & {\cellcolor[HTML]{CBD2B5}} \color[HTML]{000000} \bfseries 0.006 & {\cellcolor[HTML]{CBD2B5}} \color[HTML]{000000} \bfseries 0.006 & {\cellcolor[HTML]{D7DCC6}} \color[HTML]{000000} 0.008 & {\cellcolor[HTML]{D0D7BD}} \color[HTML]{000000} 0.007 & {\cellcolor[HTML]{CDD4B8}} \color[HTML]{000000} 0.007 & {\cellcolor[HTML]{CDD4B9}} \color[HTML]{000000} 0.007 & {\cellcolor[HTML]{C7CFB0}} \color[HTML]{000000} \bfseries 0.006 \\
\bottomrule
\end{tabular}

  \end{adjustbox}
\end{table}
\begin{table}[htbp]
  \setlength{\tabcolsep}{6pt} \centering
  \sisetup{uncertainty-mode=separate, reset-text-series=false,
    text-series-to-math=true, propagate-math-font=true}%
  \caption{ Results of the CAP experiments in terms of Winkler score ($\mathcal{W}$)\modified{, for vanilla accuracy}. }
  \label{tab:main_results_w}
  \begin{adjustbox}{max width=\textwidth, max totalheight=0.95\textheight}
    \begin{tabular}{llcccc|ccccccc}
\toprule
 &  & \multicolumn{11}{c}{$\mathcal{W}$} \\
\cmidrule(l){3-13}
 &  & \multicolumn{4}{c|}{Baseline methods} & \multicolumn{7}{c}{Our methods} \\
\cmidrule(l){3-13}
 &  & \multicolumn{1}{c}{\rotatebox{90}{DoC}} & \multicolumn{1}{c}{\rotatebox{90}{QuAcc}} & \multicolumn{1}{c}{\rotatebox{90}{LEAP}} & \multicolumn{1}{c|}{\rotatebox{90}{AC}} & \multicolumn{1}{c}{\rotatebox{90}{\sqsh}} & \multicolumn{1}{c}{\rotatebox{90}{\sqshbs}} & \multicolumn{1}{c}{\rotatebox{90}{\pq}} & \multicolumn{1}{c}{\rotatebox{90}{\bcappop}} & \multicolumn{1}{c}{\rotatebox{90}{\bcapsample}} & \multicolumn{1}{c}{\rotatebox{90}{\bcaphf}} & \multicolumn{1}{c}{\rotatebox{90}{\bcapkdey}} \\
\midrule
\multirow[c]{15}{*}{LR} & \textsf{spambase} & {\cellcolor[HTML]{FFFFFF}} \color[HTML]{000000} 0.299 & {\cellcolor[HTML]{FFFFFF}} \color[HTML]{000000} 0.483 & {\cellcolor[HTML]{F3F4ED}} \color[HTML]{000000} 0.205 & {\cellcolor[HTML]{C5CDAD}} \color[HTML]{000000} \bfseries 0.032 & {\cellcolor[HTML]{C6CEAE}} \color[HTML]{000000} 0.036 & {\cellcolor[HTML]{C6CEAE}} \color[HTML]{000000} 0.036 & {\cellcolor[HTML]{CBD2B6}} \color[HTML]{000000} 0.056 & {\cellcolor[HTML]{C9D0B3}} \color[HTML]{000000} 0.047 & {\cellcolor[HTML]{C9D0B2}} \color[HTML]{000000} 0.046 & {\cellcolor[HTML]{CBD2B5}} \color[HTML]{000000} 0.055 & {\cellcolor[HTML]{C6CEAE}} \color[HTML]{000000} 0.035 \\
\bottomrule
\end{tabular}

  \end{adjustbox}
\end{table}
Tables~\ref{tab:main_results_ae} and~\ref{tab:main_results_w} report,
respectively, the full set of experiments in terms of AE and Winkler 
score ($\mathcal{W}$) (lower is better for both measures). 
Boldface indicates, for a given row, methods that obtain the the best 
result or a result that is statystically not significantly different 
from the best according to a Wilcoxon signed-rank test at significance
level $0.01$.
The cell colouring is meant to ease visual inspection. For both tables 
and each classifier-dataset combination, colours are assigned locally 
within the corresponding row. Specifically, we consider the standard
deviation for the distribution of scores obtained by all methods
across all test sets. The method with the best mean score in the row
is coloured green. Methods whose mean score differs from the best mean
score by more than one standard deviation are coloured white, while
intermediate cases are coloured according to a green-to-white gradient,
based on their distance from the best mean.

\begin{table}[htbp]
  \setlength{\tabcolsep}{6pt} \centering
  \sisetup{reset-text-series=false, text-series-to-math=true,
  propagate-math-font=true}%
  \setlength{\tabcolsep}{2pt}
  \caption{Results of the CAP experiments in terms of coverage
  ($\mathcal{C}$) and amplitude ($\mathcal{A}$). For
  coverage, green cells indicate the values within the 
  nominal level $0.95\pm0.10$; for amplitude green cells 
  indicate the values below 0.05.}
  \label{tab:coverage_amplitude}
  \begin{adjustbox}{max width=\textwidth, max totalheight=0.95\textheight}
\begin{tabular}{llcccc|ccccccc|cccc|ccccccc}
\toprule
 &  & \multicolumn{11}{c|}{$\mathcal{C}$} & \multicolumn{11}{c}{$\mathcal{A}$} \\
\cmidrule(r){3-13}\cmidrule(l){14-24}
 &  & \multicolumn{4}{c|}{Baseline methods} & \multicolumn{7}{c|}{Our methods} & \multicolumn{4}{c|}{Baseline methods} & \multicolumn{7}{c}{Our methods} \\
\cmidrule(r){3-13}\cmidrule(l){14-24}
 &  & \multicolumn{1}{c}{\rotatebox{90}{DoC}} & \multicolumn{1}{c}{\rotatebox{90}{QuAcc}} & \multicolumn{1}{c}{\rotatebox{90}{LEAP}} & \multicolumn{1}{c|}{\rotatebox{90}{AC}} & \multicolumn{1}{c}{\rotatebox{90}{\sqsh}} & \multicolumn{1}{c}{\rotatebox{90}{\sqshbs}} & \multicolumn{1}{c}{\rotatebox{90}{\pq}} & \multicolumn{1}{c}{\rotatebox{90}{\bcappop}} & \multicolumn{1}{c}{\rotatebox{90}{\bcapsample}} & \multicolumn{1}{c}{\rotatebox{90}{\bcaphf}} & \multicolumn{1}{c|}{\rotatebox{90}{\bcapkdey}} & \multicolumn{1}{c}{\rotatebox{90}{DoC}} & \multicolumn{1}{c}{\rotatebox{90}{QuAcc}} & \multicolumn{1}{c}{\rotatebox{90}{LEAP}} & \multicolumn{1}{c|}{\rotatebox{90}{AC}} & \multicolumn{1}{c}{\rotatebox{90}{\sqsh}} & \multicolumn{1}{c}{\rotatebox{90}{\sqshbs}} & \multicolumn{1}{c}{\rotatebox{90}{\pq}} & \multicolumn{1}{c}{\rotatebox{90}{\bcappop}} & \multicolumn{1}{c}{\rotatebox{90}{\bcapsample}} & \multicolumn{1}{c}{\rotatebox{90}{\bcaphf}} & \multicolumn{1}{c}{\rotatebox{90}{\bcapkdey}} \\
\bottomrule
\end{tabular}

  \end{adjustbox}
\end{table}
Table~\ref{tab:coverage_amplitude} reports, for the same
experiments, the mean coverage ($\mathcal{C}$) and the mean amplitude
($\mathcal{A}$) of the predicted intervals across the 100 test sets of
each classifier-dataset combination. The two measures complement the 
Winkler score and should be read together, as in 
Figure~\ref{fig:amplitude_vs_coverage}, since a small amplitude
is desirable only when the coverage is close to the nominal level.

The baselines return the narrowest intervals (LEAP, DoC and
AC obtain the smallest amplitude on 38, 17 and 16 combinations,
respectively), but their coverage is below 0.50 on 33 (AC) to 54 (DoC)
of the 75 combinations. Among the resampling-based variants, the mean
coverage grows from \sqsh\ (0.565) to \sqshbs\ (0.641) and \pq\
(0.782), at the cost of wider intervals (mean amplitude 0.035, 0.049
and 0.117, respectively). \bcapkdey\ offers the best balance between
the two measures: its coverage is within 0.10 of the nominal level on
49 combinations, while its intervals remain relatively narrow (mean 
amplitude 0.089)
and it shares with \sqshbs\ the largest number of combinations that
are green for both measures (25 each); unlike \bcapkdey, however,
\sqshbs\ reaches a coverage within 0.10 of the nominal level on only
33 combinations, and falls below 0.50 on 21.

\section{Other Measures}
\label{app:other-measures}
\begin{table}[htbp]
  \setlength{\tabcolsep}{6pt} \centering
  \sisetup{uncertainty-mode=separate, reset-text-series=false,
    text-series-to-math=true, propagate-math-font=true}%
  \caption{\modified{Results of the CAP experiments in terms of AE,
  for macro-averaged and binary $F_1$. Boldface and colours as in
  Table~\ref{tab:main_results_ae}.}}
  \label{tab:f1_results_ae}%
  \begin{adjustbox}{max width=\textwidth, max totalheight=0.95\textheight}
\begin{tabular}{llccc|ccccccc}
\toprule
 &  & \multicolumn{10}{c}{$\mathrm{AE}$} \\
\cmidrule(l){3-12}
 &  & \multicolumn{3}{c|}{Baseline methods} & \multicolumn{7}{c}{Our methods} \\
\cmidrule(l){3-12}
 &  & \multicolumn{1}{c}{\rotatebox{90}{DoC}} & \multicolumn{1}{c}{\rotatebox{90}{QuAcc}} & \multicolumn{1}{c|}{\rotatebox{90}{LEAP}} & \multicolumn{1}{c}{\rotatebox{90}{\sqsh}} & \multicolumn{1}{c}{\rotatebox{90}{\sqshbs}} & \multicolumn{1}{c}{\rotatebox{90}{\pq}} & \multicolumn{1}{c}{\rotatebox{90}{\bcappop}} & \multicolumn{1}{c}{\rotatebox{90}{\bcapsample}} & \multicolumn{1}{c}{\rotatebox{90}{\bcaphf}} & \multicolumn{1}{c}{\rotatebox{90}{\bcapkdey}} \\
\midrule
\multirow[c]{15}{*}{LR} & \textsf{spambase} & {\cellcolor[HTML]{FFFFFF}} \color[HTML]{000000} 0.069 & {\cellcolor[HTML]{F3F5EE}} \color[HTML]{000000} 0.051 & {\cellcolor[HTML]{CCD3B7}} \color[HTML]{000000} \bfseries 0.019 & {\cellcolor[HTML]{CED5BA}} \color[HTML]{000000} 0.021 & {\cellcolor[HTML]{CFD6BB}} \color[HTML]{000000} 0.022 & {\cellcolor[HTML]{D3D9C0}} \color[HTML]{000000} 0.024 & {\cellcolor[HTML]{C9D1B3}} \color[HTML]{000000} \bfseries 0.017 & {\cellcolor[HTML]{C9D0B3}} \color[HTML]{000000} \bfseries 0.016 & {\cellcolor[HTML]{CAD1B3}} \color[HTML]{000000} \bfseries 0.017 & {\cellcolor[HTML]{C5CDAD}} \color[HTML]{000000} \bfseries 0.013 \\
 & \textsf{semeion} & {\cellcolor[HTML]{E2E6D7}} \color[HTML]{000000} 0.063 & {\cellcolor[HTML]{FFFFFF}} \color[HTML]{000000} 0.146 & {\cellcolor[HTML]{CFD6BB}} \color[HTML]{000000} 0.045 & {\cellcolor[HTML]{EAEDE2}} \color[HTML]{000000} 0.070 & {\cellcolor[HTML]{EDEFE5}} \color[HTML]{000000} 0.072 & {\cellcolor[HTML]{DBE0CD}} \color[HTML]{000000} 0.056 & {\cellcolor[HTML]{C6CEAE}} \color[HTML]{000000} 0.036 & {\cellcolor[HTML]{C5CDAD}} \color[HTML]{000000} \bfseries 0.036 & {\cellcolor[HTML]{D4DAC2}} \color[HTML]{000000} 0.049 & {\cellcolor[HTML]{D3D9C1}} \color[HTML]{000000} 0.049 \\
\bottomrule
\end{tabular}

  \end{adjustbox}
\end{table}
\begin{table}[htbp]
  \setlength{\tabcolsep}{6pt} \centering
  \sisetup{uncertainty-mode=separate, reset-text-series=false,
    text-series-to-math=true, propagate-math-font=true}%
  \caption{\modified{Results of the CAP experiments in terms of
  Winkler score ($\mathcal{W}$), for macro-averaged and binary $F_1$. Boldface
  and colours as in Table~\ref{tab:main_results_w}.}}
  \label{tab:f1_results_w}%
  \begin{adjustbox}{max width=\textwidth, max totalheight=0.95\textheight}
    \begin{tabular}{llccc|ccccccc}
\toprule
 &  & \multicolumn{10}{c}{$\mathcal{W}$} \\
\cmidrule(l){3-12}
 &  & \multicolumn{3}{c|}{Baseline methods} & \multicolumn{7}{c}{Our methods} \\
\cmidrule(l){3-12}
 &  & \multicolumn{1}{c}{\rotatebox{90}{DoC}} & \multicolumn{1}{c}{\rotatebox{90}{QuAcc}} & \multicolumn{1}{c|}{\rotatebox{90}{LEAP}} & \multicolumn{1}{c}{\rotatebox{90}{\sqsh}} & \multicolumn{1}{c}{\rotatebox{90}{\sqshbs}} & \multicolumn{1}{c}{\rotatebox{90}{\pq}} & \multicolumn{1}{c}{\rotatebox{90}{\bcappop}} & \multicolumn{1}{c}{\rotatebox{90}{\bcapsample}} & \multicolumn{1}{c}{\rotatebox{90}{\bcaphf}} & \multicolumn{1}{c}{\rotatebox{90}{\bcapkdey}} \\
\midrule
\multirow[c]{15}{*}{LR} & \textsf{spambase} & {\cellcolor[HTML]{F4F5EF}} \color[HTML]{000000} 0.900 & {\cellcolor[HTML]{E4E8D9}} \color[HTML]{000000} 0.630 & {\cellcolor[HTML]{CCD3B7}} \color[HTML]{000000} 0.213 & {\cellcolor[HTML]{D4DAC2}} \color[HTML]{000000} \bfseries 0.342 & {\cellcolor[HTML]{C8D0B2}} \color[HTML]{000000} 0.145 & {\cellcolor[HTML]{C8CFB1}} \color[HTML]{000000} 0.133 & {\cellcolor[HTML]{C5CDAD}} \color[HTML]{000000} \bfseries 0.087 & {\cellcolor[HTML]{C6CEAE}} \color[HTML]{000000} 0.102 & {\cellcolor[HTML]{C6CEAE}} \color[HTML]{000000} 0.103 & {\cellcolor[HTML]{C6CEAE}} \color[HTML]{000000} 0.102 \\
 & \textsf{semeion} & {\cellcolor[HTML]{FFFFFF}} \color[HTML]{000000} 2.084 & {\cellcolor[HTML]{FFFFFF}} \color[HTML]{000000} 4.520 & {\cellcolor[HTML]{EEF1E7}} \color[HTML]{000000} 1.360 & {\cellcolor[HTML]{EEF1E7}} \color[HTML]{000000} 1.364 & {\cellcolor[HTML]{EAEDE1}} \color[HTML]{000000} 1.238 & {\cellcolor[HTML]{E4E8DA}} \color[HTML]{000000} 1.090 & {\cellcolor[HTML]{C5CDAD}} \color[HTML]{000000} \bfseries 0.220 & {\cellcolor[HTML]{C6CDAE}} \color[HTML]{000000} 0.236 & {\cellcolor[HTML]{C8CFB1}} \color[HTML]{000000} 0.294 & {\cellcolor[HTML]{D5DBC3}} \color[HTML]{000000} 0.656 \\
\bottomrule
\end{tabular}

  \end{adjustbox}
\end{table}
Tables~\ref{tab:f1_results_ae} and~\ref{tab:f1_results_w}
report the results of the experiments of
Appendix~\ref{app:fulltable} when the measure $A$ to be predicted is
$F_1$ instead of vanilla accuracy. We use macro-average $F_1$ in multiclass datasets and standard binary $F_1$ in binary datasets. Boldface and
colours follow the same conventions as before. AC is not included, since it
predicts vanilla accuracy directly from the confidence scores of $h$ and
gives no estimate of $F_1$; average ranks are thus computed among ten
methods instead of eleven.

The picture is close to that of vanilla accuracy.
\bcapkdey\ obtains the best average rank for both measures (3.13 for
AE and 2.71 for $\mathcal{W}$, against 3.67 and 3.15 for vanilla
accuracy), and is in the best group on 48 and 41 of the 75
combinations, respectively (while it was 40 and 37 for vanilla accuracy). For AE,
\sqshbs\ (3.89) and \sqsh\ (4.03) come next, ahead of LEAP (4.51),
which was second for vanilla accuracy, while DoC, which was in the
best group on 19 combinations for vanilla accuracy, is comparable to the best only on
6 combinations. For the Winkler score, the order of the best methods is the same
as for vanilla accuracy: \bcapkdey\ is followed by \bcaphf\ (3.36),
\sqshbs\ (3.60) and \pq\ (4.28). As for vanilla accuracy, \bcappop\
and \bcapsample\ remain behind \bcaphf\ and \bcapkdey\ on both
measures.

\section{Surrogate Quantifier in Resampling-Based Methods}
\label{app:pacckdey}

Table~\ref{tab:pacckdey} provides a full comparison of the
resampling-based variants using PACC or KDEy as the surrogate
quantifier. Although the table reports test performance,
our choice of surrogate quantifier was based exclusively
on validation data. KDEy often yields slightly better results
than PACC, although the differences are not statistically
significant in most cases.

 \begin{table}[p]
  \centering
  \caption{\modified{Mean AE and Winkler score ($\mathcal{W}$) across
  the 100 test sets of each combination of dataset and classifier, for
  vanilla accuracy, of \sqsh, \sqshbs\ and \pq\ with PACC and with
  KDEy as the surrogate quantifier. Within each pair of versions of the
  same method, the green cell marks the better mean, and $\dag$ marks
  both values when they are not statistically significantly different
  according to a Wilcoxon signed-rank test at significance level 0.01.
  The last rows report, for each method, the number of combinations on
  which it is better than (Wins), not significantly different from (Ties), and worse
  than (Losses) the other version of the same method, and its average rank
  among the six methods over the 75 combinations.}}
  \label{tab:pacckdey}
  \begin{adjustbox}{max width=\textwidth, max totalheight=0.87\textheight}
\begin{tabular}{llcc|cc|cc|cc|cc|cc}
\toprule
 &  & \multicolumn{6}{c|}{$\mathrm{AE}$} & \multicolumn{6}{c}{$\mathcal{W}$} \\
\cmidrule(r){3-8}\cmidrule(l){9-14}
 &  & \multicolumn{1}{c}{\rotatebox{90}{\sqsh{}-PACC}} & \multicolumn{1}{c|}{\rotatebox{90}{\sqsh{}-KDEy}} & \multicolumn{1}{c}{\rotatebox{90}{\sqshbs{}-PACC}} & \multicolumn{1}{c|}{\rotatebox{90}{\sqshbs{}-KDEy}} & \multicolumn{1}{c}{\rotatebox{90}{\pq{}-PACC}} & \multicolumn{1}{c|}{\rotatebox{90}{\pq{}-KDEy}} & \multicolumn{1}{c}{\rotatebox{90}{\sqsh{}-PACC}} & \multicolumn{1}{c|}{\rotatebox{90}{\sqsh{}-KDEy}} & \multicolumn{1}{c}{\rotatebox{90}{\sqshbs{}-PACC}} & \multicolumn{1}{c|}{\rotatebox{90}{\sqshbs{}-KDEy}} & \multicolumn{1}{c}{\rotatebox{90}{\pq{}-PACC}} & \multicolumn{1}{c}{\rotatebox{90}{\pq{}-KDEy}} \\
\midrule
\multirow[c]{15}{*}{LR} & \textsf{spambase} & 0.006$^{\dag}$ & {\cellcolor[HTML]{C5CDAD}} \color[HTML]{000000} 0.006$^{\dag}$ & {\cellcolor[HTML]{C5CDAD}} \color[HTML]{000000} 0.006$^{\dag}$ & 0.006$^{\dag}$ & {\cellcolor[HTML]{C5CDAD}} \color[HTML]{000000} 0.008$^{\dag}$ & 0.008$^{\dag}$ & 0.036$^{\dag}$ & {\cellcolor[HTML]{C5CDAD}} \color[HTML]{000000} 0.036$^{\dag}$ & 0.036$^{\dag}$ & {\cellcolor[HTML]{C5CDAD}} \color[HTML]{000000} 0.036$^{\dag}$ & 0.056$^{\dag}$ & {\cellcolor[HTML]{C5CDAD}} \color[HTML]{000000} 0.056$^{\dag}$ \\
 & \textsf{semeion} & {\cellcolor[HTML]{C5CDAD}} \color[HTML]{000000} 0.039$^{\phantom{\dag}}$ & 0.041$^{\phantom{\dag}}$ & {\cellcolor[HTML]{C5CDAD}} \color[HTML]{000000} 0.039$^{\phantom{\dag}}$ & 0.041$^{\phantom{\dag}}$ & 0.040$^{\phantom{\dag}}$ & {\cellcolor[HTML]{C5CDAD}} \color[HTML]{000000} 0.038$^{\phantom{\dag}}$ & {\cellcolor[HTML]{C5CDAD}} \color[HTML]{000000} 0.927$^{\phantom{\dag}}$ & 1.006$^{\phantom{\dag}}$ & {\cellcolor[HTML]{C5CDAD}} \color[HTML]{000000} 0.882$^{\phantom{\dag}}$ & 0.969$^{\phantom{\dag}}$ & 0.807$^{\phantom{\dag}}$ & {\cellcolor[HTML]{C5CDAD}} \color[HTML]{000000} 0.774$^{\phantom{\dag}}$ \\
\bottomrule
\end{tabular}

  \end{adjustbox}
\end{table}

\section{Other Baselines}
\label{app:other-baselines}
\begin{table}[htbp]
  \setlength{\tabcolsep}{6pt} \centering
  \sisetup{reset-text-series=false, text-series-to-math=true,
  propagate-math-font=true}%
  \caption{ Results on the binary datasets for all baselines and
  \bcapkdey\ in terms of AE and Winkler score ($\mathcal{W}$); lower 
  is better. Boldface indicates methods that obtain the best result 
  or a result that is statistically tied to the best according to a 
  Wilcoxon signed-rank test at significance level 0.01 for a given 
  row and measure. Cells are colored according to the
  distance of their mean score from the best mean score of the row:
  from green for the best to white at one standard deviation
  or more from it, where the standard deviation is that of the 
  scores obtained by all methods across all test sets of the row.}
  \label{tab:binary_baseline}
  \begin{adjustbox}{max width=\textwidth}
    \begin{tabular}{llccccc|c|ccccc|c}
\toprule
 &  & \multicolumn{6}{c|}{$\mathrm{AE}$} & \multicolumn{6}{c}{$\mathcal{W}$} \\
\cmidrule(r){3-8}\cmidrule(l){9-14}
 &  & \multicolumn{5}{c|}{Baseline methods} & \multicolumn{1}{c|}{Our methods} & \multicolumn{5}{c|}{Baseline methods} & \multicolumn{1}{c}{Our methods} \\
\cmidrule(r){3-8}\cmidrule(l){9-14}
 &  & \multicolumn{1}{c}{\rotatebox{90}{DoC}} & \multicolumn{1}{c}{\rotatebox{90}{QuAcc}} & \multicolumn{1}{c}{\rotatebox{90}{LEAP}} & \multicolumn{1}{c}{\rotatebox{90}{AC}} & \multicolumn{1}{c|}{\rotatebox{90}{CBPE}} & \multicolumn{1}{c|}{\rotatebox{90}{\bcapkdey}} & \multicolumn{1}{c}{\rotatebox{90}{DoC}} & \multicolumn{1}{c}{\rotatebox{90}{QuAcc}} & \multicolumn{1}{c}{\rotatebox{90}{LEAP}} & \multicolumn{1}{c}{\rotatebox{90}{AC}} & \multicolumn{1}{c|}{\rotatebox{90}{CBPE}} & \multicolumn{1}{c}{\rotatebox{90}{\bcapkdey}} \\
\midrule
\multirow[c]{5}{*}{LR} & \textsf{spambase} & {\cellcolor[HTML]{ECEEE4}} \color[HTML]{000000} 0.014 & {\cellcolor[HTML]{FFFFFF}} \color[HTML]{000000} 0.033 & {\cellcolor[HTML]{CAD1B4}} \color[HTML]{000000} \bfseries 0.006 & {\cellcolor[HTML]{C5CDAD}} \color[HTML]{000000} \bfseries 0.005 & {\cellcolor[HTML]{C5CDAD}} \color[HTML]{000000} \bfseries 0.005 & {\cellcolor[HTML]{C7CFAF}} \color[HTML]{000000} \bfseries 0.006 & {\cellcolor[HTML]{FCFCFB}} \color[HTML]{000000} 0.299 & {\cellcolor[HTML]{FFFFFF}} \color[HTML]{000000} 0.483 & {\cellcolor[HTML]{E9ECDF}} \color[HTML]{000000} 0.205 & {\cellcolor[HTML]{C5CDAD}} \color[HTML]{000000} \bfseries 0.032 & {\cellcolor[HTML]{C5CDAD}} \color[HTML]{000000} 0.033 & {\cellcolor[HTML]{C6CEAE}} \color[HTML]{000000} 0.035 \\
 & \textsf{semeion} & {\cellcolor[HTML]{C6CEAE}} \color[HTML]{000000} \bfseries 0.009 & {\cellcolor[HTML]{FFFFFF}} \color[HTML]{000000} 0.112 & {\cellcolor[HTML]{E1E5D5}} \color[HTML]{000000} 0.030 & {\cellcolor[HTML]{C5CDAD}} \color[HTML]{000000} \bfseries 0.008 & {\cellcolor[HTML]{C5CDAD}} \color[HTML]{000000} \bfseries 0.008 & {\cellcolor[HTML]{DCE1CE}} \color[HTML]{000000} 0.026 & {\cellcolor[HTML]{C5CDAD}} \color[HTML]{000000} \bfseries 0.063 & {\cellcolor[HTML]{FFFFFF}} \color[HTML]{000000} 3.738 & {\cellcolor[HTML]{E3E7D8}} \color[HTML]{000000} 0.879 & {\cellcolor[HTML]{C5CDAD}} \color[HTML]{000000} \bfseries 0.071 & {\cellcolor[HTML]{C5CDAE}} \color[HTML]{000000} \bfseries 0.073 & {\cellcolor[HTML]{CCD3B7}} \color[HTML]{000000} 0.253 \\
 & \textsf{german} & {\cellcolor[HTML]{DADFCA}} \color[HTML]{000000} 0.040 & {\cellcolor[HTML]{FFFFFF}} \color[HTML]{000000} 0.150 & {\cellcolor[HTML]{DCE1CD}} \color[HTML]{000000} 0.042 & {\cellcolor[HTML]{CDD4B8}} \color[HTML]{000000} 0.025 & {\cellcolor[HTML]{CDD4B8}} \color[HTML]{000000} 0.025 & {\cellcolor[HTML]{C5CDAD}} \color[HTML]{000000} \bfseries 0.016 & {\cellcolor[HTML]{D7DCC6}} \color[HTML]{000000} 0.674 & {\cellcolor[HTML]{FFFFFF}} \color[HTML]{000000} 3.129 & {\cellcolor[HTML]{DCE1CE}} \color[HTML]{000000} 0.853 & {\cellcolor[HTML]{CDD4B8}} \color[HTML]{000000} 0.388 & {\cellcolor[HTML]{CDD4B9}} \color[HTML]{000000} 0.394 & {\cellcolor[HTML]{C5CDAD}} \color[HTML]{000000} \bfseries 0.143 \\
 & \textsf{tictactoe} & {\cellcolor[HTML]{C5CDAD}} \color[HTML]{000000} \bfseries 0.004 & {\cellcolor[HTML]{FFFFFF}} \color[HTML]{000000} 0.024 & {\cellcolor[HTML]{D1D8BE}} \color[HTML]{000000} 0.006 & {\cellcolor[HTML]{ECEEE4}} \color[HTML]{000000} 0.011 & {\cellcolor[HTML]{ECEEE4}} \color[HTML]{000000} 0.011 & {\cellcolor[HTML]{FFFFFF}} \color[HTML]{000000} 0.016 & {\cellcolor[HTML]{C5CDAD}} \color[HTML]{000000} \bfseries 0.086 & {\cellcolor[HTML]{FFFFFF}} \color[HTML]{000000} 0.910 & {\cellcolor[HTML]{D4DAC2}} \color[HTML]{000000} 0.186 & {\cellcolor[HTML]{D4DAC2}} \color[HTML]{000000} 0.186 & {\cellcolor[HTML]{D4DAC2}} \color[HTML]{000000} 0.186 & {\cellcolor[HTML]{D1D7BE}} \color[HTML]{000000} 0.165 \\
 & \textsf{mammographic} & {\cellcolor[HTML]{FFFFFF}} \color[HTML]{000000} 0.086 & {\cellcolor[HTML]{FFFFFF}} \color[HTML]{000000} 0.141 & {\cellcolor[HTML]{DADFCB}} \color[HTML]{000000} 0.059 & {\cellcolor[HTML]{DFE3D2}} \color[HTML]{000000} 0.062 & {\cellcolor[HTML]{DFE3D2}} \color[HTML]{000000} 0.062 & {\cellcolor[HTML]{C5CDAD}} \color[HTML]{000000} \bfseries 0.045 & {\cellcolor[HTML]{FFFFFF}} \color[HTML]{000000} 3.435 & {\cellcolor[HTML]{FFFFFF}} \color[HTML]{000000} 4.127 & {\cellcolor[HTML]{FFFFFF}} \color[HTML]{000000} 2.340 & {\cellcolor[HTML]{F4F6F0}} \color[HTML]{000000} 1.783 & {\cellcolor[HTML]{F5F6F1}} \color[HTML]{000000} 1.794 & {\cellcolor[HTML]{C5CDAD}} \color[HTML]{000000} \bfseries 0.633 \\
\cline{1-14}
\multirow[c]{5}{*}{kNN} & \textsf{spambase} & {\cellcolor[HTML]{D7DCC6}} \color[HTML]{000000} 0.010 & {\cellcolor[HTML]{FFFFFF}} \color[HTML]{000000} 0.034 & {\cellcolor[HTML]{CCD3B6}} \color[HTML]{000000} 0.008 & {\cellcolor[HTML]{CED5BA}} \color[HTML]{000000} 0.008 & {\cellcolor[HTML]{CED5BA}} \color[HTML]{000000} 0.008 & {\cellcolor[HTML]{C5CDAD}} \color[HTML]{000000} \bfseries 0.006 & {\cellcolor[HTML]{CAD1B4}} \color[HTML]{000000} 0.062 & {\cellcolor[HTML]{FFFFFF}} \color[HTML]{000000} 0.533 & {\cellcolor[HTML]{E8ECDF}} \color[HTML]{000000} 0.219 & {\cellcolor[HTML]{C7CFB0}} \color[HTML]{000000} 0.048 & {\cellcolor[HTML]{C7CFB0}} \color[HTML]{000000} 0.048 & {\cellcolor[HTML]{C5CDAD}} \color[HTML]{000000} \bfseries 0.038 \\
 & \textsf{semeion} & {\cellcolor[HTML]{FFFFFF}} \color[HTML]{000000} 0.040 & {\cellcolor[HTML]{DBE0CC}} \color[HTML]{000000} 0.012 & {\cellcolor[HTML]{EAEDE2}} \color[HTML]{000000} 0.016 & {\cellcolor[HTML]{EEF1E8}} \color[HTML]{000000} 0.018 & {\cellcolor[HTML]{EEF1E8}} \color[HTML]{000000} 0.018 & {\cellcolor[HTML]{C5CDAD}} \color[HTML]{000000} \bfseries 0.007 & {\cellcolor[HTML]{FFFFFF}} \color[HTML]{000000} 1.179 & {\cellcolor[HTML]{C9D0B2}} \color[HTML]{000000} 0.078 & {\cellcolor[HTML]{ECEEE4}} \color[HTML]{000000} 0.390 & {\cellcolor[HTML]{ECEFE5}} \color[HTML]{000000} 0.396 & {\cellcolor[HTML]{EDEFE5}} \color[HTML]{000000} 0.401 & {\cellcolor[HTML]{C5CDAD}} \color[HTML]{000000} \bfseries 0.046 \\
 & \textsf{german} & {\cellcolor[HTML]{FFFFFF}} \color[HTML]{000000} 0.209 & {\cellcolor[HTML]{FFFFFF}} \color[HTML]{000000} 0.112 & {\cellcolor[HTML]{D4DAC2}} \color[HTML]{000000} 0.042 & {\cellcolor[HTML]{C5CDAD}} \color[HTML]{000000} \bfseries 0.023 & {\cellcolor[HTML]{C5CDAD}} \color[HTML]{000000} \bfseries 0.023 & {\cellcolor[HTML]{C8D0B2}} \color[HTML]{000000} \bfseries 0.027 & {\cellcolor[HTML]{FFFFFF}} \color[HTML]{000000} 6.076 & {\cellcolor[HTML]{E2E6D6}} \color[HTML]{000000} 1.383 & {\cellcolor[HTML]{CED5B9}} \color[HTML]{000000} \bfseries 0.569 & {\cellcolor[HTML]{C8D0B2}} \color[HTML]{000000} \bfseries 0.360 & {\cellcolor[HTML]{C8D0B2}} \color[HTML]{000000} \bfseries 0.361 & {\cellcolor[HTML]{C5CDAD}} \color[HTML]{000000} \bfseries 0.224 \\
 & \textsf{tictactoe} & {\cellcolor[HTML]{FFFFFF}} \color[HTML]{000000} 0.026 & {\cellcolor[HTML]{FFFFFF}} \color[HTML]{000000} 0.033 & {\cellcolor[HTML]{FFFFFF}} \color[HTML]{000000} 0.030 & {\cellcolor[HTML]{CFD6BB}} \color[HTML]{000000} 0.015 & {\cellcolor[HTML]{CFD6BB}} \color[HTML]{000000} 0.015 & {\cellcolor[HTML]{C5CDAD}} \color[HTML]{000000} \bfseries 0.013 & {\cellcolor[HTML]{FFFFFF}} \color[HTML]{000000} 0.693 & {\cellcolor[HTML]{FFFFFF}} \color[HTML]{000000} 0.683 & {\cellcolor[HTML]{FFFFFF}} \color[HTML]{000000} 0.988 & {\cellcolor[HTML]{D7DCC6}} \color[HTML]{000000} 0.263 & {\cellcolor[HTML]{D8DDC7}} \color[HTML]{000000} 0.272 & {\cellcolor[HTML]{C5CDAD}} \color[HTML]{000000} \bfseries 0.124 \\
 & \textsf{mammographic} & {\cellcolor[HTML]{C5CDAD}} \color[HTML]{000000} \bfseries 0.030 & {\cellcolor[HTML]{FFFFFF}} \color[HTML]{000000} 0.131 & {\cellcolor[HTML]{D5DBC4}} \color[HTML]{000000} 0.041 & {\cellcolor[HTML]{D4DAC2}} \color[HTML]{000000} 0.040 & {\cellcolor[HTML]{D4DAC2}} \color[HTML]{000000} 0.040 & {\cellcolor[HTML]{D9DEC9}} \color[HTML]{000000} 0.043 & {\cellcolor[HTML]{D6DBC5}} \color[HTML]{000000} 0.986 & {\cellcolor[HTML]{FFFFFF}} \color[HTML]{000000} 3.648 & {\cellcolor[HTML]{F3F4EE}} \color[HTML]{000000} 1.596 & {\cellcolor[HTML]{CFD6BB}} \color[HTML]{000000} 0.848 & {\cellcolor[HTML]{D0D6BC}} \color[HTML]{000000} 0.861 & {\cellcolor[HTML]{C5CDAD}} \color[HTML]{000000} \bfseries 0.634 \\
\cline{1-14}
\multirow[c]{5}{*}{SVM} & \textsf{spambase} & {\cellcolor[HTML]{EFF1E8}} \color[HTML]{000000} 0.018 & {\cellcolor[HTML]{FFFFFF}} \color[HTML]{000000} 0.037 & {\cellcolor[HTML]{C7CFB0}} \color[HTML]{000000} \bfseries 0.008 & {\cellcolor[HTML]{D3D9C0}} \color[HTML]{000000} 0.011 & {\cellcolor[HTML]{D3D9C0}} \color[HTML]{000000} 0.011 & {\cellcolor[HTML]{C5CDAD}} \color[HTML]{000000} \bfseries 0.007 & {\cellcolor[HTML]{FFFFFF}} \color[HTML]{000000} 0.616 & {\cellcolor[HTML]{FFFFFF}} \color[HTML]{000000} 0.710 & {\cellcolor[HTML]{E1E5D4}} \color[HTML]{000000} 0.253 & {\cellcolor[HTML]{CDD4B8}} \color[HTML]{000000} \bfseries 0.100 & {\cellcolor[HTML]{CDD4B8}} \color[HTML]{000000} \bfseries 0.100 & {\cellcolor[HTML]{C5CDAD}} \color[HTML]{000000} \bfseries 0.038 \\
 & \textsf{semeion} & {\cellcolor[HTML]{FFFFFF}} \color[HTML]{000000} 0.068 & {\cellcolor[HTML]{DBE0CD}} \color[HTML]{000000} 0.017 & {\cellcolor[HTML]{CCD3B6}} \color[HTML]{000000} 0.008 & {\cellcolor[HTML]{EAEDE1}} \color[HTML]{000000} 0.024 & {\cellcolor[HTML]{EAEDE1}} \color[HTML]{000000} 0.024 & {\cellcolor[HTML]{C5CDAD}} \color[HTML]{000000} \bfseries 0.005 & {\cellcolor[HTML]{FFFFFF}} \color[HTML]{000000} 1.934 & {\cellcolor[HTML]{CAD2B4}} \color[HTML]{000000} 0.119 & {\cellcolor[HTML]{CCD3B8}} \color[HTML]{000000} 0.160 & {\cellcolor[HTML]{EEF0E6}} \color[HTML]{000000} 0.755 & {\cellcolor[HTML]{EEF0E7}} \color[HTML]{000000} 0.761 & {\cellcolor[HTML]{C5CDAD}} \color[HTML]{000000} \bfseries 0.025 \\
 & \textsf{german} & {\cellcolor[HTML]{F5F6F1}} \color[HTML]{000000} 0.091 & {\cellcolor[HTML]{FFFFFF}} \color[HTML]{000000} 0.125 & {\cellcolor[HTML]{D3D9C1}} \color[HTML]{000000} \bfseries 0.065 & {\cellcolor[HTML]{DDE1CF}} \color[HTML]{000000} 0.072 & {\cellcolor[HTML]{DDE1CF}} \color[HTML]{000000} 0.072 & {\cellcolor[HTML]{C5CDAD}} \color[HTML]{000000} \bfseries 0.054 & {\cellcolor[HTML]{F8F9F6}} \color[HTML]{000000} 2.106 & {\cellcolor[HTML]{E1E5D4}} \color[HTML]{000000} 1.565 & {\cellcolor[HTML]{CED5BA}} \color[HTML]{000000} \bfseries 1.138 & {\cellcolor[HTML]{F6F7F2}} \color[HTML]{000000} 2.042 & {\cellcolor[HTML]{F6F7F2}} \color[HTML]{000000} 2.054 & {\cellcolor[HTML]{C5CDAD}} \color[HTML]{000000} \bfseries 0.927 \\
 & \textsf{tictactoe} & {\cellcolor[HTML]{FFFFFF}} \color[HTML]{000000} 0.013 & {\cellcolor[HTML]{D7DDC7}} \color[HTML]{000000} 0.006 & {\cellcolor[HTML]{C5CDAD}} \color[HTML]{000000} \bfseries 0.004 & {\cellcolor[HTML]{EBEEE3}} \color[HTML]{000000} 0.008 & {\cellcolor[HTML]{EBEEE3}} \color[HTML]{000000} 0.008 & {\cellcolor[HTML]{C7CFB0}} \color[HTML]{000000} \bfseries 0.004 & {\cellcolor[HTML]{FFFFFF}} \color[HTML]{000000} 0.310 & {\cellcolor[HTML]{C8D0B1}} \color[HTML]{000000} 0.037 & {\cellcolor[HTML]{CED5BA}} \color[HTML]{000000} \bfseries 0.066 & {\cellcolor[HTML]{F4F6F0}} \color[HTML]{000000} 0.238 & {\cellcolor[HTML]{F5F6F0}} \color[HTML]{000000} 0.240 & {\cellcolor[HTML]{C5CDAD}} \color[HTML]{000000} \bfseries 0.024 \\
 & \textsf{mammographic} & {\cellcolor[HTML]{FFFFFF}} \color[HTML]{000000} 0.056 & {\cellcolor[HTML]{C5CDAD}} \color[HTML]{000000} \bfseries 0.036 & {\cellcolor[HTML]{FFFFFF}} \color[HTML]{000000} 0.061 & {\cellcolor[HTML]{FFFFFF}} \color[HTML]{000000} 0.068 & {\cellcolor[HTML]{FFFFFF}} \color[HTML]{000000} 0.068 & {\cellcolor[HTML]{FFFFFF}} \color[HTML]{000000} 0.058 & {\cellcolor[HTML]{FFFFFF}} \color[HTML]{000000} 1.661 & {\cellcolor[HTML]{C5CDAD}} \color[HTML]{000000} \bfseries 0.218 & {\cellcolor[HTML]{FFFFFF}} \color[HTML]{000000} 2.341 & {\cellcolor[HTML]{FFFFFF}} \color[HTML]{000000} 1.987 & {\cellcolor[HTML]{FFFFFF}} \color[HTML]{000000} 2.001 & {\cellcolor[HTML]{FFFFFF}} \color[HTML]{000000} 1.263 \\
\cline{1-14}
\multirow[c]{5}{*}{MLP} & \textsf{spambase} & {\cellcolor[HTML]{E2E6D6}} \color[HTML]{000000} 0.009 & {\cellcolor[HTML]{FFFFFF}} \color[HTML]{000000} 0.014 & {\cellcolor[HTML]{CBD2B6}} \color[HTML]{000000} \bfseries 0.006 & {\cellcolor[HTML]{C8CFB1}} \color[HTML]{000000} \bfseries 0.006 & {\cellcolor[HTML]{C8CFB1}} \color[HTML]{000000} \bfseries 0.006 & {\cellcolor[HTML]{C5CDAD}} \color[HTML]{000000} \bfseries 0.005 & {\cellcolor[HTML]{EFF1E8}} \color[HTML]{000000} 0.133 & {\cellcolor[HTML]{DBE0CD}} \color[HTML]{000000} 0.088 & {\cellcolor[HTML]{FFFFFF}} \color[HTML]{000000} 0.195 & {\cellcolor[HTML]{C5CDAD}} \color[HTML]{000000} 0.035 & {\cellcolor[HTML]{C5CDAD}} \color[HTML]{000000} \bfseries 0.035 & {\cellcolor[HTML]{C6CEAF}} \color[HTML]{000000} 0.037 \\
 & \textsf{semeion} & {\cellcolor[HTML]{C5CDAD}} \color[HTML]{000000} \bfseries 0.013 & {\cellcolor[HTML]{FFFFFF}} \color[HTML]{000000} 0.052 & {\cellcolor[HTML]{F4F6F0}} \color[HTML]{000000} 0.028 & {\cellcolor[HTML]{FBFBF9}} \color[HTML]{000000} 0.030 & {\cellcolor[HTML]{FBFBF9}} \color[HTML]{000000} 0.030 & {\cellcolor[HTML]{EDEFE6}} \color[HTML]{000000} 0.026 & {\cellcolor[HTML]{C5CDAD}} \color[HTML]{000000} \bfseries 0.168 & {\cellcolor[HTML]{FFFFFF}} \color[HTML]{000000} 0.898 & {\cellcolor[HTML]{FFFFFF}} \color[HTML]{000000} 0.829 & {\cellcolor[HTML]{FFFFFF}} \color[HTML]{000000} 0.934 & {\cellcolor[HTML]{FFFFFF}} \color[HTML]{000000} 0.940 & {\cellcolor[HTML]{DAE0CB}} \color[HTML]{000000} 0.380 \\
 & \textsf{german} & {\cellcolor[HTML]{C9D0B2}} \color[HTML]{000000} 0.021 & {\cellcolor[HTML]{FFFFFF}} \color[HTML]{000000} 0.261 & {\cellcolor[HTML]{CCD3B7}} \color[HTML]{000000} 0.027 & {\cellcolor[HTML]{C7CEAF}} \color[HTML]{000000} \bfseries 0.018 & {\cellcolor[HTML]{C7CEAF}} \color[HTML]{000000} \bfseries 0.018 & {\cellcolor[HTML]{C5CDAD}} \color[HTML]{000000} \bfseries 0.015 & {\cellcolor[HTML]{C5CDAD}} \color[HTML]{000000} 0.115 & {\cellcolor[HTML]{FFFFFF}} \color[HTML]{000000} 5.680 & {\cellcolor[HTML]{CCD3B6}} \color[HTML]{000000} 0.390 & {\cellcolor[HTML]{C8CFB1}} \color[HTML]{000000} \bfseries 0.221 & {\cellcolor[HTML]{C8CFB1}} \color[HTML]{000000} \bfseries 0.223 & {\cellcolor[HTML]{C5CDAD}} \color[HTML]{000000} \bfseries 0.102 \\
 & \textsf{tictactoe} & {\cellcolor[HTML]{CBD2B5}} \color[HTML]{000000} 0.005 & {\cellcolor[HTML]{FFFFFF}} \color[HTML]{000000} 0.026 & {\cellcolor[HTML]{C6CEAF}} \color[HTML]{000000} \bfseries 0.004 & {\cellcolor[HTML]{CAD1B4}} \color[HTML]{000000} \bfseries 0.005 & {\cellcolor[HTML]{CAD1B4}} \color[HTML]{000000} \bfseries 0.005 & {\cellcolor[HTML]{C5CDAD}} \color[HTML]{000000} \bfseries 0.004 & {\cellcolor[HTML]{D2D8BF}} \color[HTML]{000000} 0.116 & {\cellcolor[HTML]{FFFFFF}} \color[HTML]{000000} 0.741 & {\cellcolor[HTML]{D0D7BD}} \color[HTML]{000000} 0.104 & {\cellcolor[HTML]{C9D0B2}} \color[HTML]{000000} 0.050 & {\cellcolor[HTML]{C9D0B2}} \color[HTML]{000000} 0.050 & {\cellcolor[HTML]{C5CDAD}} \color[HTML]{000000} \bfseries 0.025 \\
 & \textsf{mammographic} & {\cellcolor[HTML]{FFFFFF}} \color[HTML]{000000} 0.085 & {\cellcolor[HTML]{FFFFFF}} \color[HTML]{000000} 0.097 & {\cellcolor[HTML]{F5F7F2}} \color[HTML]{000000} 0.076 & {\cellcolor[HTML]{C5CDAD}} \color[HTML]{000000} \bfseries 0.054 & {\cellcolor[HTML]{C5CDAD}} \color[HTML]{000000} \bfseries 0.054 & {\cellcolor[HTML]{D3D9C1}} \color[HTML]{000000} 0.060 & {\cellcolor[HTML]{FFFFFF}} \color[HTML]{000000} 3.009 & {\cellcolor[HTML]{DFE4D2}} \color[HTML]{000000} \bfseries 1.893 & {\cellcolor[HTML]{FFFFFF}} \color[HTML]{000000} 2.967 & {\cellcolor[HTML]{C7CFB0}} \color[HTML]{000000} \bfseries 1.438 & {\cellcolor[HTML]{C8D0B2}} \color[HTML]{000000} \bfseries 1.455 & {\cellcolor[HTML]{C5CDAD}} \color[HTML]{000000} \bfseries 1.394 \\
\cline{1-14}
\multirow[c]{5}{*}{RF} & \textsf{spambase} & {\cellcolor[HTML]{D0D7BD}} \color[HTML]{000000} \bfseries 0.012 & {\cellcolor[HTML]{FFFFFF}} \color[HTML]{000000} 0.025 & {\cellcolor[HTML]{D1D8BF}} \color[HTML]{000000} 0.012 & {\cellcolor[HTML]{C5CDAD}} \color[HTML]{000000} \bfseries 0.010 & {\cellcolor[HTML]{C5CDAD}} \color[HTML]{000000} \bfseries 0.010 & {\cellcolor[HTML]{C7CFB0}} \color[HTML]{000000} \bfseries 0.010 & {\cellcolor[HTML]{FFFFFF}} \color[HTML]{000000} 0.439 & {\cellcolor[HTML]{FFFFFF}} \color[HTML]{000000} 0.334 & {\cellcolor[HTML]{FFFFFF}} \color[HTML]{000000} 0.413 & {\cellcolor[HTML]{CBD2B6}} \color[HTML]{000000} \bfseries 0.076 & {\cellcolor[HTML]{CBD2B6}} \color[HTML]{000000} \bfseries 0.076 & {\cellcolor[HTML]{C5CDAD}} \color[HTML]{000000} \bfseries 0.045 \\
 & \textsf{semeion} & {\cellcolor[HTML]{F2F3EC}} \color[HTML]{000000} 0.020 & {\cellcolor[HTML]{FFFFFF}} \color[HTML]{000000} 0.044 & {\cellcolor[HTML]{CBD2B5}} \color[HTML]{000000} \bfseries 0.009 & {\cellcolor[HTML]{C5CDAD}} \color[HTML]{000000} \bfseries 0.007 & {\cellcolor[HTML]{C5CDAD}} \color[HTML]{000000} \bfseries 0.007 & {\cellcolor[HTML]{C9D1B3}} \color[HTML]{000000} \bfseries 0.009 & {\cellcolor[HTML]{FAFBF8}} \color[HTML]{000000} 0.420 & {\cellcolor[HTML]{FFFFFF}} \color[HTML]{000000} 0.707 & {\cellcolor[HTML]{CCD3B7}} \color[HTML]{000000} 0.105 & {\cellcolor[HTML]{C5CDAD}} \color[HTML]{000000} \bfseries 0.055 & {\cellcolor[HTML]{C5CDAD}} \color[HTML]{000000} 0.055 & {\cellcolor[HTML]{C7CEAF}} \color[HTML]{000000} 0.066 \\
 & \textsf{german} & {\cellcolor[HTML]{D4DAC3}} \color[HTML]{000000} \bfseries 0.028 & {\cellcolor[HTML]{FFFFFF}} \color[HTML]{000000} 0.068 & {\cellcolor[HTML]{E9ECDF}} \color[HTML]{000000} 0.039 & {\cellcolor[HTML]{C6CEAE}} \color[HTML]{000000} \bfseries 0.020 & {\cellcolor[HTML]{C6CEAE}} \color[HTML]{000000} \bfseries 0.020 & {\cellcolor[HTML]{C5CDAD}} \color[HTML]{000000} \bfseries 0.020 & {\cellcolor[HTML]{D9DFCA}} \color[HTML]{000000} \bfseries 0.373 & {\cellcolor[HTML]{EDEFE5}} \color[HTML]{000000} 0.561 & {\cellcolor[HTML]{E9ECDF}} \color[HTML]{000000} \bfseries 0.523 & {\cellcolor[HTML]{D1D8BF}} \color[HTML]{000000} \bfseries 0.295 & {\cellcolor[HTML]{D2D8BF}} \color[HTML]{000000} \bfseries 0.298 & {\cellcolor[HTML]{C5CDAD}} \color[HTML]{000000} \bfseries 0.173 \\
 & \textsf{tictactoe} & {\cellcolor[HTML]{CED5BA}} \color[HTML]{000000} \bfseries 0.008 & {\cellcolor[HTML]{FFFFFF}} \color[HTML]{000000} 0.030 & {\cellcolor[HTML]{D2D8BF}} \color[HTML]{000000} 0.009 & {\cellcolor[HTML]{C9D0B3}} \color[HTML]{000000} \bfseries 0.007 & {\cellcolor[HTML]{C9D0B3}} \color[HTML]{000000} \bfseries 0.007 & {\cellcolor[HTML]{C5CDAD}} \color[HTML]{000000} \bfseries 0.007 & {\cellcolor[HTML]{D3D9C0}} \color[HTML]{000000} \bfseries 0.102 & {\cellcolor[HTML]{FFFFFF}} \color[HTML]{000000} 0.632 & {\cellcolor[HTML]{E2E6D6}} \color[HTML]{000000} 0.179 & {\cellcolor[HTML]{D8DDC7}} \color[HTML]{000000} 0.127 & {\cellcolor[HTML]{D8DEC8}} \color[HTML]{000000} 0.131 & {\cellcolor[HTML]{C5CDAD}} \color[HTML]{000000} \bfseries 0.034 \\
 & \textsf{mammographic} & {\cellcolor[HTML]{ECEFE5}} \color[HTML]{000000} 0.049 & {\cellcolor[HTML]{E8EBDE}} \color[HTML]{000000} 0.048 & {\cellcolor[HTML]{FDFEFD}} \color[HTML]{000000} 0.055 & {\cellcolor[HTML]{CDD3B8}} \color[HTML]{000000} 0.039 & {\cellcolor[HTML]{CDD3B8}} \color[HTML]{000000} 0.039 & {\cellcolor[HTML]{C5CDAD}} \color[HTML]{000000} \bfseries 0.036 & {\cellcolor[HTML]{FFFFFF}} \color[HTML]{000000} 1.365 & {\cellcolor[HTML]{C5CDAD}} \color[HTML]{000000} \bfseries 0.404 & {\cellcolor[HTML]{FFFFFF}} \color[HTML]{000000} 2.182 & {\cellcolor[HTML]{E0E4D3}} \color[HTML]{000000} 0.803 & {\cellcolor[HTML]{E1E5D4}} \color[HTML]{000000} 0.814 & {\cellcolor[HTML]{C6CEAF}} \color[HTML]{000000} \bfseries 0.425 \\
\midrule
\multicolumn{2}{l}{Avg.\ rank} & {4.24} & {5.28} & {3.60} & {3.00} & {2.88} & {\bfseries 2.00} & {4.32} & {4.56} & {4.48} & {2.66} & {3.46} & {\bfseries 1.52} \\
\bottomrule
\end{tabular}

  \end{adjustbox}
\end{table}
\noindent 
Table~\ref{tab:binary_baseline} reports the results on the 5
binary datasets, the only ones on which CBPE can be evaluated
(Section~\ref{sec:baselines}), together with the other baselines and
\bcapkdey. Since both CBPE and AC take as point estimate the expected
value of the Poisson-binomial distribution induced by the confidence
of the classifier they obtain the same AE on all the 25 combinations;
they differ only in how the interval is derived from this distribution,
and CBPE obtains a slightly higher Winkler score than AC on 18 combinations. 
Both depend on posterior probabilities calibrated for the target 
distribution, a condition that is difficult to guarantee under PPS 
even after recalibration (we use the PPS-robust calibrator \lsbin~\citep{lsbin.2021}). 
\bcapkdey\ obtains the best average rank for both measures, and 
the lowest Winkler score on 17 of the 25 combinations; CBPE obtains 
a lower Winkler score than \bcapkdey\ on 4 of them only.

\section{Ablation on Tempering}
\label{sec:temperingablation}
\begin{table}[p]
  \centering
    \caption{Effect of temperature calibration for \bcapkdey.
    Mean AE and Winkler score ($\mathcal{W}$) across the 100 test
    sets are reported before calibration ($\tau=1$) and after
    calibration ($\tau=\tau_{\mathrm{cal}}$), with the temperature
    selected using validation data. Green cells indicate the better
    of the two values, compared before rounding.}
  \label{tab:tempering}
  \begin{adjustbox}{max width=\textwidth, max
    totalheight=0.94\textheight}
    \begin{tabular}{llccccc}
\toprule
 &  & \multicolumn{5}{c}{\bcapkdey} \\
 &  & $\tau$ & \multicolumn{2}{c}{AE} & \multicolumn{2}{c}{$\mathcal{W}$} \\
 &  & $\tau_{\mathrm{cal}}$ & $1$ & $\tau_{\mathrm{cal}}$ & $1$ & $\tau_{\mathrm{cal}}$ \\
\midrule
\multirow[c]{15}{*}{LR} & \texttt{german} & 8 & 0.022 & \cellcolor[HTML]{C5CDAD} 0.016 & 0.175 & \cellcolor[HTML]{C5CDAD} 0.143 \\
 & \texttt{mammographic} & 8 & 0.046 & \cellcolor[HTML]{C5CDAD} 0.045 & 1.024 & \cellcolor[HTML]{C5CDAD} 0.633 \\
 & \texttt{semeion} & 8 & 0.026 & \cellcolor[HTML]{C5CDAD} 0.026 & 0.518 & \cellcolor[HTML]{C5CDAD} 0.253 \\
 & \texttt{spambase} & 8 & 0.006 & \cellcolor[HTML]{C5CDAD} 0.006 & \cellcolor[HTML]{C5CDAD} 0.032 & 0.035 \\
 & \texttt{tictactoe} & 8 & 0.016 & \cellcolor[HTML]{C5CDAD} 0.016 & 0.246 & \cellcolor[HTML]{C5CDAD} 0.165 \\
 & \texttt{connect-4} & 2 & 0.019 & \cellcolor[HTML]{C5CDAD} 0.019 & \cellcolor[HTML]{C5CDAD} 0.116 & 0.125 \\
 & \texttt{nursery} & 8 & 0.010 & \cellcolor[HTML]{C5CDAD} 0.010 & 0.075 & \cellcolor[HTML]{C5CDAD} 0.054 \\
 & \texttt{shuttle} & 8 & \cellcolor[HTML]{C5CDAD} 0.062 & 0.066 & 0.576 & \cellcolor[HTML]{C5CDAD} 0.370 \\
 & \texttt{wine-quality} & 8 & 0.087 & \cellcolor[HTML]{C5CDAD} 0.068 & 1.724 & \cellcolor[HTML]{C5CDAD} 0.399 \\
 & \texttt{dry-bean} & 8 & 0.010 & \cellcolor[HTML]{C5CDAD} 0.010 & 0.073 & \cellcolor[HTML]{C5CDAD} 0.059 \\
 & \texttt{poker\_hand} & 0.5 & \cellcolor[HTML]{C5CDAD} 0.162 & 0.259 & \cellcolor[HTML]{C5CDAD} 0.624 & 1.487 \\
 & \texttt{hand\_digits} & 8 & \cellcolor[HTML]{C5CDAD} 0.008 & 0.009 & 0.055 & \cellcolor[HTML]{C5CDAD} 0.043 \\
 & \texttt{chess} & 8 & \cellcolor[HTML]{C5CDAD} 0.027 & 0.028 & 0.186 & \cellcolor[HTML]{C5CDAD} 0.160 \\
 & \texttt{isolet} & 2 & 0.010 & \cellcolor[HTML]{C5CDAD} 0.010 & 0.082 & \cellcolor[HTML]{C5CDAD} 0.081 \\
 & \texttt{letter} & 2 & \cellcolor[HTML]{C5CDAD} 0.013 & 0.014 & \cellcolor[HTML]{C5CDAD} 0.081 & 0.082 \\
\cmidrule(lr){1-7}
\multirow[c]{15}{*}{kNN} & \texttt{german} & 8 & \cellcolor[HTML]{C5CDAD} 0.022 & 0.027 & \cellcolor[HTML]{C5CDAD} 0.130 & 0.224 \\
 & \texttt{mammographic} & 8 & 0.044 & \cellcolor[HTML]{C5CDAD} 0.043 & 0.953 & \cellcolor[HTML]{C5CDAD} 0.634 \\
 & \texttt{semeion} & 8 & \cellcolor[HTML]{C5CDAD} 0.006 & 0.007 & 0.055 & \cellcolor[HTML]{C5CDAD} 0.046 \\
 & \texttt{spambase} & 4 & 0.006 & \cellcolor[HTML]{C5CDAD} 0.006 & \cellcolor[HTML]{C5CDAD} 0.037 & 0.038 \\
 & \texttt{tictactoe} & 8 & 0.013 & \cellcolor[HTML]{C5CDAD} 0.013 & 0.200 & \cellcolor[HTML]{C5CDAD} 0.124 \\
 & \texttt{connect-4} & 4 & \cellcolor[HTML]{C5CDAD} 0.022 & 0.023 & \cellcolor[HTML]{C5CDAD} 0.126 & 0.151 \\
 & \texttt{nursery} & 8 & 0.017 & \cellcolor[HTML]{C5CDAD} 0.016 & 0.146 & \cellcolor[HTML]{C5CDAD} 0.102 \\
 & \texttt{shuttle} & 4 & 0.016 & \cellcolor[HTML]{C5CDAD} 0.015 & 0.141 & \cellcolor[HTML]{C5CDAD} 0.097 \\
 & \texttt{wine-quality} & 8 & 0.110 & \cellcolor[HTML]{C5CDAD} 0.069 & 2.546 & \cellcolor[HTML]{C5CDAD} 0.307 \\
 & \texttt{dry-bean} & 1 & 0.012 & \cellcolor[HTML]{C5CDAD} 0.012 & 0.096 & \cellcolor[HTML]{C5CDAD} 0.096 \\
 & \texttt{poker\_hand} & 4 & 0.197 & \cellcolor[HTML]{C5CDAD} 0.096 & 2.485 & \cellcolor[HTML]{C5CDAD} 0.438 \\
 & \texttt{hand\_digits} & 8 & 0.003 & \cellcolor[HTML]{C5CDAD} 0.003 & 0.017 & \cellcolor[HTML]{C5CDAD} 0.016 \\
 & \texttt{chess} & 4 & \cellcolor[HTML]{C5CDAD} 0.016 & 0.018 & 0.130 & \cellcolor[HTML]{C5CDAD} 0.125 \\
 & \texttt{isolet} & 2 & \cellcolor[HTML]{C5CDAD} 0.013 & 0.014 & 0.125 & \cellcolor[HTML]{C5CDAD} 0.119 \\
 & \texttt{letter} & 8 & 0.007 & \cellcolor[HTML]{C5CDAD} 0.006 & 0.037 & \cellcolor[HTML]{C5CDAD} 0.031 \\
\cmidrule(lr){1-7}
\multirow[c]{15}{*}{SVM} & \texttt{german} & 1 & 0.054 & \cellcolor[HTML]{C5CDAD} 0.054 & 0.927 & \cellcolor[HTML]{C5CDAD} 0.927 \\
 & \texttt{mammographic} & 8 & 0.060 & \cellcolor[HTML]{C5CDAD} 0.058 & 1.601 & \cellcolor[HTML]{C5CDAD} 1.263 \\
 & \texttt{semeion} & 8 & 0.005 & \cellcolor[HTML]{C5CDAD} 0.005 & 0.027 & \cellcolor[HTML]{C5CDAD} 0.025 \\
 & \texttt{spambase} & 8 & 0.007 & \cellcolor[HTML]{C5CDAD} 0.007 & 0.039 & \cellcolor[HTML]{C5CDAD} 0.038 \\
 & \texttt{tictactoe} & 8 & 0.004 & \cellcolor[HTML]{C5CDAD} 0.004 & \cellcolor[HTML]{C5CDAD} 0.022 & 0.024 \\
 & \texttt{connect-4} & 2 & 0.019 & \cellcolor[HTML]{C5CDAD} 0.018 & 0.141 & \cellcolor[HTML]{C5CDAD} 0.121 \\
 & \texttt{nursery} & 8 & 0.005 & \cellcolor[HTML]{C5CDAD} 0.005 & 0.042 & \cellcolor[HTML]{C5CDAD} 0.025 \\
 & \texttt{shuttle} & 8 & \cellcolor[HTML]{C5CDAD} 0.012 & 0.014 & \cellcolor[HTML]{C5CDAD} 0.104 & 0.152 \\
 & \texttt{wine-quality} & 8 & 0.102 & \cellcolor[HTML]{C5CDAD} 0.073 & 1.794 & \cellcolor[HTML]{C5CDAD} 0.333 \\
 & \texttt{dry-bean} & 4 & 0.008 & \cellcolor[HTML]{C5CDAD} 0.008 & 0.052 & \cellcolor[HTML]{C5CDAD} 0.047 \\
 & \texttt{poker\_hand} & 8 & 0.121 & \cellcolor[HTML]{C5CDAD} 0.098 & 2.067 & \cellcolor[HTML]{C5CDAD} 0.623 \\
 & \texttt{hand\_digits} & 8 & 0.002 & \cellcolor[HTML]{C5CDAD} 0.002 & 0.015 & \cellcolor[HTML]{C5CDAD} 0.015 \\
 & \texttt{chess} & 2 & 0.016 & \cellcolor[HTML]{C5CDAD} 0.016 & 0.099 & \cellcolor[HTML]{C5CDAD} 0.093 \\
 & \texttt{isolet} & 1 & 0.018 & \cellcolor[HTML]{C5CDAD} 0.018 & 0.317 & \cellcolor[HTML]{C5CDAD} 0.317 \\
 & \texttt{letter} & 8 & \cellcolor[HTML]{C5CDAD} 0.007 & 0.010 & \cellcolor[HTML]{C5CDAD} 0.043 & 0.052 \\
\cmidrule(lr){1-7}
\multirow[c]{15}{*}{MLP} & \texttt{german} & 2 & 0.016 & \cellcolor[HTML]{C5CDAD} 0.015 & 0.123 & \cellcolor[HTML]{C5CDAD} 0.102 \\
 & \texttt{mammographic} & 8 & 0.061 & \cellcolor[HTML]{C5CDAD} 0.060 & 1.701 & \cellcolor[HTML]{C5CDAD} 1.394 \\
 & \texttt{semeion} & 8 & 0.026 & \cellcolor[HTML]{C5CDAD} 0.026 & 0.594 & \cellcolor[HTML]{C5CDAD} 0.380 \\
 & \texttt{spambase} & 8 & 0.005 & \cellcolor[HTML]{C5CDAD} 0.005 & \cellcolor[HTML]{C5CDAD} 0.035 & 0.037 \\
 & \texttt{tictactoe} & 8 & 0.004 & \cellcolor[HTML]{C5CDAD} 0.004 & \cellcolor[HTML]{C5CDAD} 0.023 & 0.025 \\
 & \texttt{connect-4} & 8 & 0.030 & \cellcolor[HTML]{C5CDAD} 0.029 & 0.262 & \cellcolor[HTML]{C5CDAD} 0.174 \\
 & \texttt{nursery} & 1 & 0.008 & \cellcolor[HTML]{C5CDAD} 0.008 & 0.252 & \cellcolor[HTML]{C5CDAD} 0.252 \\
 & \texttt{shuttle} & 1 & 0.013 & \cellcolor[HTML]{C5CDAD} 0.013 & 0.110 & \cellcolor[HTML]{C5CDAD} 0.110 \\
 & \texttt{wine-quality} & 8 & 0.103 & \cellcolor[HTML]{C5CDAD} 0.081 & 2.172 & \cellcolor[HTML]{C5CDAD} 0.430 \\
 & \texttt{dry-bean} & 0.5 & 0.007 & \cellcolor[HTML]{C5CDAD} 0.007 & \cellcolor[HTML]{C5CDAD} 0.044 & 0.046 \\
 & \texttt{poker\_hand} & 8 & 0.047 & \cellcolor[HTML]{C5CDAD} 0.042 & 0.520 & \cellcolor[HTML]{C5CDAD} 0.240 \\
 & \texttt{hand\_digits} & 0.5 & 0.002 & \cellcolor[HTML]{C5CDAD} 0.002 & \cellcolor[HTML]{C5CDAD} 0.017 & 0.018 \\
 & \texttt{chess} & 4 & \cellcolor[HTML]{C5CDAD} 0.021 & 0.023 & 0.157 & \cellcolor[HTML]{C5CDAD} 0.123 \\
 & \texttt{isolet} & 2 & 0.008 & \cellcolor[HTML]{C5CDAD} 0.008 & 0.057 & \cellcolor[HTML]{C5CDAD} 0.055 \\
 & \texttt{letter} & 1 & 0.014 & \cellcolor[HTML]{C5CDAD} 0.014 & 0.113 & \cellcolor[HTML]{C5CDAD} 0.113 \\
\cmidrule(lr){1-7}
\multirow[c]{15}{*}{RF} & \texttt{german} & 8 & 0.028 & \cellcolor[HTML]{C5CDAD} 0.020 & 0.298 & \cellcolor[HTML]{C5CDAD} 0.173 \\
 & \texttt{mammographic} & 8 & 0.037 & \cellcolor[HTML]{C5CDAD} 0.036 & 0.670 & \cellcolor[HTML]{C5CDAD} 0.425 \\
 & \texttt{semeion} & 8 & 0.009 & \cellcolor[HTML]{C5CDAD} 0.009 & 0.109 & \cellcolor[HTML]{C5CDAD} 0.066 \\
 & \texttt{spambase} & 8 & 0.010 & \cellcolor[HTML]{C5CDAD} 0.010 & 0.071 & \cellcolor[HTML]{C5CDAD} 0.045 \\
 & \texttt{tictactoe} & 8 & 0.007 & \cellcolor[HTML]{C5CDAD} 0.007 & 0.053 & \cellcolor[HTML]{C5CDAD} 0.034 \\
 & \texttt{connect-4} & 1 & 0.016 & \cellcolor[HTML]{C5CDAD} 0.016 & 0.100 & \cellcolor[HTML]{C5CDAD} 0.100 \\
 & \texttt{nursery} & 8 & 0.005 & \cellcolor[HTML]{C5CDAD} 0.005 & \cellcolor[HTML]{C5CDAD} 0.026 & 0.031 \\
 & \texttt{shuttle} & 0.5 & 0.013 & \cellcolor[HTML]{C5CDAD} 0.013 & \cellcolor[HTML]{C5CDAD} 0.130 & 0.167 \\
 & \texttt{wine-quality} & 8 & 0.037 & \cellcolor[HTML]{C5CDAD} 0.033 & 0.442 & \cellcolor[HTML]{C5CDAD} 0.204 \\
 & \texttt{dry-bean} & 4 & \cellcolor[HTML]{C5CDAD} 0.011 & 0.012 & 0.103 & \cellcolor[HTML]{C5CDAD} 0.079 \\
 & \texttt{poker\_hand} & 8 & 0.133 & \cellcolor[HTML]{C5CDAD} 0.094 & 3.679 & \cellcolor[HTML]{C5CDAD} 0.746 \\
 & \texttt{hand\_digits} & 0.5 & 0.003 & \cellcolor[HTML]{C5CDAD} 0.003 & 0.025 & \cellcolor[HTML]{C5CDAD} 0.024 \\
 & \texttt{chess} & 8 & \cellcolor[HTML]{C5CDAD} 0.014 & 0.018 & \cellcolor[HTML]{C5CDAD} 0.093 & 0.106 \\
 & \texttt{isolet} & 4 & \cellcolor[HTML]{C5CDAD} 0.028 & 0.029 & \cellcolor[HTML]{C5CDAD} 0.624 & 0.636 \\
 & \texttt{letter} & 2 & 0.016 & \cellcolor[HTML]{C5CDAD} 0.016 & \cellcolor[HTML]{C5CDAD} 0.226 & 0.229 \\
\cmidrule(lr){1-7}
\bottomrule
\end{tabular}

  \end{adjustbox}
\end{table}
\noindent This appendix complements the ablation on tempering of
\bcapkdey\ discussed in Section~\ref{sec:experiments:main}. 
Raising the likelihood to the power $1/\tau$ amounts to
counting the data $\tau$ times less: 
a temperature can thus widen
an interval that is too narrow, or narrow one that is wider than
needed, but it cannot move an interval whose centre is displaced.

Table~\ref{tab:tempering} reports, for vanilla accuracy, the selected
temperature $\tau_{\mathrm{cal}}$
and the mean AE and Winkler score at $\tau=1$ (no calibration) and at
$\tau_{\mathrm{cal}}$ (after calibration). 
For \bcapkdey, the selection widens the
intervals almost everywhere: 
$\tau_{\mathrm{cal}}>1$
on 63 of the 75 combinations, and $\tau_{\mathrm{cal}}=8$, the largest
value we consider, on 45 of them, implying that its intervals at $\tau=1$
are too narrow, and suggesting calibration is needed.
The mean Winkler score drops from 0.439 to 0.230. 
The mean AE changes only slightly, from 0.029 to 0.027, consistent with the limited effect of tempering on the posterior centre.

\end{document}